\documentclass[10pt,twocolumn,letterpaper]{article}
\usepackage[pagenumbers]{cvpr}
\usepackage{tabularx}
\usepackage{enumitem}
\usepackage{amsmath,amsfonts,bm}
\usepackage{xspace}

\def\eqref#1{equation~\ref{#1}}
\def\1{\bm{1}}

\DeclareMathAlphabet{\mathsfit}{\encodingdefault}{\sfdefault}{m}{sl}
\SetMathAlphabet{\mathsfit}{bold}{\encodingdefault}{\sfdefault}{bx}{n}

\newcommand{\method}{BRepAssemblyLLM\xspace}
\definecolor{cvprblue}{rgb}{0.21,0.49,0.74}
\usepackage[pdfversion=1.7,breaklinks,colorlinks,allcolors=cvprblue]{hyperref}
\hypersetup{
  pdftitle={BRepAssemblyLLM: Reasoning over BReps for Executable CAD Assembly},
  pdfauthor={Haopeng Sun, Sheng Jin, Wentao Liu, Chen Qian}
}

\title{BRepAssemblyLLM: Reasoning over BReps for Executable CAD Assembly}
\author{
  Haopeng Sun\thanks{Equal contribution.}\quad
  Sheng Jin\footnotemark[1]\quad
  Wentao Liu\quad
  Chen Qian\\
  SenseTime Research and Tetras.AI\\
  {\tt\small \{sunhaopeng, jinsheng, liuwentao, qianchen\}@tetras.ai}
}
\date{}

\begin{document}
\maketitle

\begin{abstract}
CAD assembly requires identifying which faces or edges mate and determining how to position one part relative to the other. We introduce \method, to our knowledge the first geometry-conditioned large language model (LLM) framework to predict both the mating-entity indices and the rigid transform from two native boundary representations (BReps). Our Topology-Aware BRep Encoder aggregates features from incident faces and edges, allowing the LLM to distinguish similar mating candidates by their surrounding geometry. The LLM selects one entity from each part, and their local frames provide the reference for predicting the relative pose. Our three-stage training strategy combines BRep--text alignment, supervised mating-entity selection, and CAD-guided group relative policy optimization (GRPO) over complete assembly actions, rewarding surface contact and penalizing interpenetration for valid placements of correctly matched entities. On the Fusion~360 Gallery benchmark, \method achieves state-of-the-art performance in pairwise CAD assembly, with $89.61\%$ top-1 connectivity accuracy and a mean pose Chamfer distance of $0.0321$. The code will be released.
\end{abstract}

\section{Introduction}

In computer-aided design (CAD), assembly is the process of positioning parts relative to one another so that their mating features satisfy the intended geometric relationships. For a pair of parts, the selected mating faces or edges serve as editable references to the original geometry~\citep{jones2021automate,thomas2018learning,campi2022cad,chen2026unicadunifiedbenchmarkuniversal}, and a rigid transformation specifies the position and orientation of one part relative to the other. To fit a shaft into a housing, for example, the designer selects the cylindrical faces of the shaft and bore to establish a common axis, then sets the insertion depth so that the shaft shoulder seats against the housing.

\begin{figure}[t]
  \centering
  \includegraphics[width=0.4\textwidth]{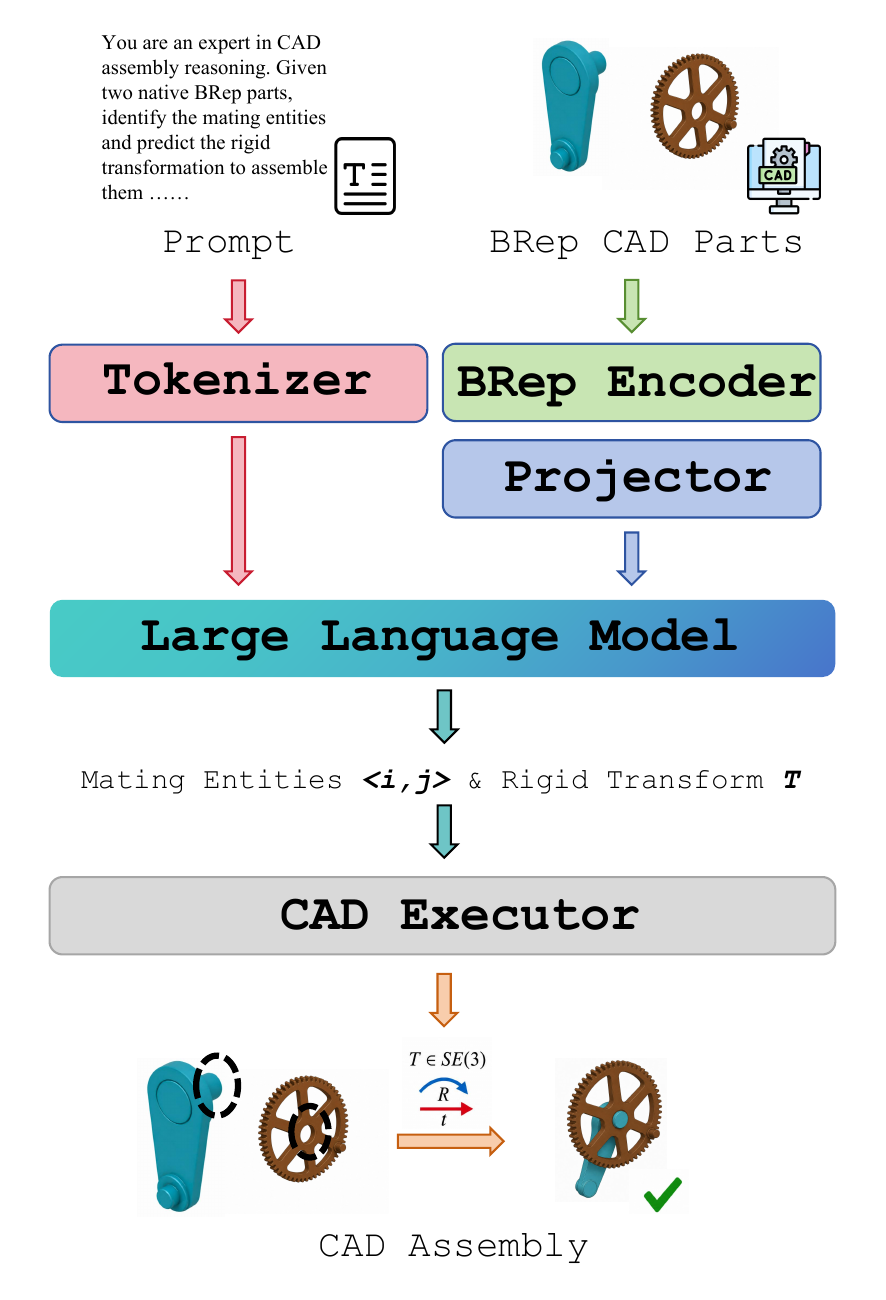}
  \caption{\method selects mating entities from two BReps and predicts the rigid transform that the CAD executor applies to assemble the parts.}
  \label{fig:overview}
  % \vspace{-5mm}
\end{figure}

Each part's native boundary representation (BRep) gives a model access to the same faces and edges that a designer uses to define a joint. Large language models (LLMs) can generate parametric parts~\citep{zhang2025flexcad,zhang2026geocad} and synthesize articulated assemblies from text or images~\citep{shui2026articadarticulatedcadassembly}. For existing parts, CADMate~\citep{chen2026cadmate} predicts a sequence of motions guided by an image of the intended assembly. CADEngBench~\citep{singh2026cadengbench} evaluates assembly reasoning with rendered part views and an atlas of indexed faces and edges. To our knowledge, no prior work has trained an LLM to predict both the mating entities and the relative pose directly from the native BReps of two unassembled parts.

We propose \method, a geometry-conditioned LLM framework that combines these predictions into a single executable assembly action (Fig.~\ref{fig:overview}). The first difficulty is deciding where the parts mate. Two bores may have the same radius even though only one has a recessed seat that fits the shaft shoulder. Comparing mating features across parts~\citep{ou2013relationship} therefore calls for information about the geometry surrounding each candidate. Our Topology-Aware BRep Encoder uses the face--edge incidence relations recorded in a BRep~\citep{lambourne2021brepnet,jones2023selfsupervised} to encode each face or edge together with its neighbors. The LLM selects a pair of these indexed entities, whose local frames then provide the coordinates for pose prediction.

We train this assembly policy in three stages. The first aligns each part's BRep representation with the embedding of its text description. The second uses annotated joints to supervise the LLM's choice of a mating face or edge on each part. In the third stage, we jointly train entity selection and pose prediction with CAD-guided group relative policy optimization (GRPO). For the same two input parts, the policy samples several assembly actions, each specifying a mating pair and a relative pose. The reward scores the entity choice and, for valid actions with a correct pair, uses CAD kernel measurements of surface proximity and solid overlap to evaluate the placement.

On the Fusion~360 Gallery assembly benchmark~\cite{willis2021fusion360dataset}, \method achieves $89.61\%$ top-1 connectivity accuracy across face--face and edge--edge candidates, compared with the $79.53\%$ reported for JoinABLe~\citep{willis2022joinable}. For pose prediction, \method achieves a mean Chamfer distance (CD) of $0.0321$ without iterative pose search, compared with $0.0580$ reported for JoinABLe with geometric search.

Our main contributions are summarized as follows:
\begin{itemize}[leftmargin=1em]
    \item We introduce \textbf{\method}, to our knowledge the first geometry-conditioned LLM framework to predict both mating-entity indices and relative pose directly from the native BReps of two CAD parts. 
    \item We design a \textbf{Topology-Aware BRep Encoder} that aggregates features from incident faces and edges to help the LLM distinguish similar candidates when selecting mating entities across parts.
    \item We develop a \textbf{three-stage training strategy} comprising BRep--text alignment, supervised mating-entity selection, and CAD-guided GRPO to jointly optimize entity selection and pose prediction.
    
\end{itemize}

\section{Related Work}
\label{sec:related}

\subsection{Native CAD Representations and Assembly}
A BRep records the geometry of each face together with the edges that bound it~\citep{ansaldi1985brep}. Datasets such as ABC and Fusion~360 Gallery make this structure available for learning from CAD models~\citep{koch2019abc,willis2021fusion360dataset}. UV-Net~\citep{jayaraman2021uvnet} combines samples of curves and surfaces with graph convolutions, while BRepNet~\citep{lambourne2021brepnet} uses oriented coedges to define local neighborhoods. Learned BRep representations can describe individual entities~\citep{jones2023selfsupervised} or summarize a whole part, as in BRepCLIP's alignment of part embeddings with images and text~\citep{usama2026brepclip}. Our encoder passes features between each face and its bounding edges while retaining one token per entity, so the LLM can compare mating candidates in their local context.

Geometric assembly methods estimate relative poses from the shapes of parts or fragments~\citep{huang2020dynamic,wu2023se3assembly,chen2022neuralshapemating}, sometimes using joint relationships~\citep{li2024categorylevel} or part--whole hierarchies~\citep{du2024generative} to guide placement. A CAD mate also records which entities on the two parts define their connection. AutoMate~\citep{jones2021automate} uses BRep topology to suggest mate completions. JoinABLe~\citep{willis2022joinable} predicts which entities define a common joint axis, then searches over placements along and about that axis using contact area and overlap volume to score candidates. \method uses contact and interpenetration to train a pose head that predicts the remaining motion from the selected pair without iterative search at inference.

\subsection{CAD Large Language Models}
CAD language models can generate modeling programs from text, images, or point clouds~\citep{khan2024text2cad,guan2025cadcoder,you2024img2cad,rukhovich2025cadrecode} and refine the resulting designs with tool feedback~\citep{mallis2024cad-assistant,alrashedy2024generating,li2025seek}. Given an existing part, BRepLLM~\citep{deng2025brepllm} answers questions about its shape and construction, while BRepCoder~\citep{kim2026brepcoder} recovers modeling code from its BRep. Pointer-CAD~\citep{qi2026pointer} uses the intermediate solid to identify where a command should act, for example by selecting the edge to round in a fillet operation. For assemblies, ArtiCAD~\citep{shui2026articadarticulatedcadassembly} specifies attachment points and joint parameters before generating the parts. CADMate~\citep{chen2026cadmate} starts with disassembled parts and uses an image of the target assembly to guide a sequence of part motions. Given only the two input BReps, \method selects one mating entity on each part. Their indices preserve editable references to the original geometry, and their local frames define how the predicted rotation and offset position one part relative to the other.

\section{Method}
\label{sec:method}

\subsection{Overview}
\label{sec:method_overview}
Given two BReps, \method first selects the entities that define the joint, then predicts the remaining motion in their local frames. During training, the CAD kernel evaluates the resulting placement and supplies feedback to the policy. We describe the assembly action space (Sec.~\ref{sec:formulation}), model architecture (Sec.~\ref{sec:brepassemblyllm}), and three-stage training strategy (Sec.~\ref{sec:understanding}).

\subsection{Assembly Action Space}
\label{sec:formulation}
Let each part $k\in\{A,B\}$ be represented by a native BRep graph:
\begin{equation}
\mathcal{G}_k=(\mathcal{F}_k,\mathcal{E}_k,\mathcal{C}_k),
\end{equation}
where $\mathcal{F}_k$ and $\mathcal{E}_k$ denote its faces and edges, respectively, and $\mathcal{C}_k$ denotes their incidence relations. Let $\mathcal{S}_k^F=\mathcal{F}_k$ and $\mathcal{S}_k^E=\mathcal{E}_k$. The type-tagged candidate space is
\begin{equation}
\mathcal{J}_{AB}=
\bigcup_{\tau\in\{F,E\}}
\bigl(\{\tau\}\times\mathcal{S}_A^\tau\times\mathcal{S}_B^\tau\bigr).
\label{eq:joint_graph}
\end{equation}
The type tag $\tau$ disambiguates native face and edge indices. Given projected BRep tokens $\mathbf H_A,\mathbf H_B$ and assembly prompt $\mathbf q$, let $x=(\mathbf H_A,\mathbf H_B,\mathbf q)$. The LLM induces a constrained entity-selection distribution $\pi_\psi(p\mid x)$ over valid $p=(\tau,i,j)\in\mathcal{J}_{AB}$. Let $\mathbf u(p)=(u_1,\ldots,u_{L(p)})$ denote the token sequence encoding the type and indices of pair $p$. Its log-probability under the constrained autoregressive decoder is
\begin{equation}
\log\pi_\psi(p\mid x)=
\sum_{r=1}^{L(p)} \log P_\psi(u_r\mid u_{<r},x).
\label{eq:mating_selection}
\end{equation}
At inference, the decoder returns a valid pair $\hat p=(\hat\tau,\hat i,\hat j)\in\mathcal{J}_{AB}$ whose indices identify native entities in Parts~A and~B. During reinforcement learning, we sample pairs from $\pi_\psi(p\mid x)$.

Rather than generating nine unconstrained rotation entries and three translations, the pose policy predicts three parameters conditioned on $p$: an axial rotation $\theta\in\mathbb R$, a normalized axial offset $d\in\mathbb R$, and a binary direction flip $f\in\{0,1\}$. The complete assembly action is
\begin{equation}
y=\left(
\begin{aligned}
\texttt{Mating Entity}&:[\tau,i,j],\\
\texttt{Pose Parameters}&:[\theta,d,f]
\end{aligned}\right).
\label{eq:structured_action}
\end{equation}
The action $y$ determines a rigid transformation from the coordinate frame of Part~B to that of Part~A:
\begin{equation}
\mathbf T_{B\rightarrow A}=
\begin{bmatrix}\mathbf R&\mathbf t\\\mathbf 0^\top&1\end{bmatrix}
\in\mathrm{SE}(3),\qquad
\mathbf R\in\mathrm{SO}(3),\;\mathbf t\in\mathbb R^3.
\label{eq:rigid_transform}
\end{equation}

\textbf{Pose computation.}
For example, an illustrative raw policy output $(F,12,7,1.5708,0.1,1)$ selects face 12 of Part~A and face 7 of Part~B, a rotation of approximately $90^\circ$, a normalized axial offset of $0.1$, and an axis-direction flip. For each selected analytic entity with a well-defined mating axis, the CAD kernel provides an axis point $\mathbf p_k$ and a unit direction $\mathbf a_k$. A local right-handed frame is built by setting its $z$-axis to $\mathbf a_k$, taking its $x$-axis from a deterministic adjacent-edge tangent projected orthogonally to $\mathbf a_k$, and setting its $y$-axis to the cross product. When a stable adjacent tangent is unavailable, the least-aligned world-coordinate axis supplies a deterministic fallback. We denote these frames by
\begin{equation}
\mathbf T_{A\leftarrow i}=\begin{bmatrix}\mathbf R_A&\mathbf p_A\\\mathbf 0^\top&1\end{bmatrix},\quad
\mathbf T_{B\leftarrow j}=\begin{bmatrix}\mathbf R_B&\mathbf p_B\\\mathbf 0^\top&1\end{bmatrix}.
\end{equation}
We express the predicted motion in the local entity frames and obtain the part-to-part transform as
\begin{equation}
\mathbf T_{B\rightarrow A}=
\mathbf T_{A\leftarrow i}
\begin{bmatrix}
\mathbf R_z(\theta)\mathbf F(f)&sd\mathbf e_z\\
\mathbf 0^\top&1
\end{bmatrix}
\mathbf T_{B\leftarrow j}^{-1},
\label{eq:pose_composition}
\end{equation}
where $\mathbf e_z=[0,0,1]^\top$, $\mathbf R_z(\theta)$ rotates about the local $z$-axis, $\mathbf F(0)=\mathbf I$, and $\mathbf F(1)=\operatorname{diag}(1,-1,-1)$. The flip is a proper $180^\circ$ rotation about the local $x$-axis, not a reflection. The scale $s=\max(D_A,D_B)$ is the larger diagonal length of the two original CAD-space bounding boxes; hence $sd$ has the native CAD length unit. All local-frame origins and the executor operate in the original CAD coordinate system, with no additional coordinate rescaling. Expanding Eq.~\ref{eq:pose_composition} gives
\begin{equation}
\begin{aligned}
\mathbf R&=\mathbf R_A\mathbf R_z(\theta)\mathbf F(f)\mathbf R_B^\top,\\
\mathbf t&=\mathbf p_A+sd\mathbf R_A\mathbf e_z-\mathbf R\mathbf p_B.
\end{aligned}
\label{eq:pose_rt}
\end{equation}
Part~A remains fixed, while the executor maps each point of Part~B as $\mathbf x_A=\mathbf R\mathbf x_B+\mathbf t$. Thus, $\mathbf t$ specifies the position of the origin of Part~B in the frame of Part~A. Since every rotational factor is in $\mathrm{SO}(3)$, the resulting rotation satisfies $\mathbf R^\top\mathbf R=\mathbf I$ and $\det(\mathbf R)=+1$ up to floating-point error. We check $\lVert\mathbf R^\top\mathbf R-\mathbf I\rVert_F<10^{-4}$ and $|\det(\mathbf R)-1|<10^{-4}$. Invalid native indices, non-finite parameters, degenerate axes, undefined local frames, or failed CAD transformations are rejected and assigned the invalid-action reward defined in Sec.~\ref{sec:rl}. This pose parameterization requires a stable mating axis. We count actions on unsupported entity types as invalid.

\begin{figure*}[t]
\centering
\includegraphics[width=1.0\linewidth]{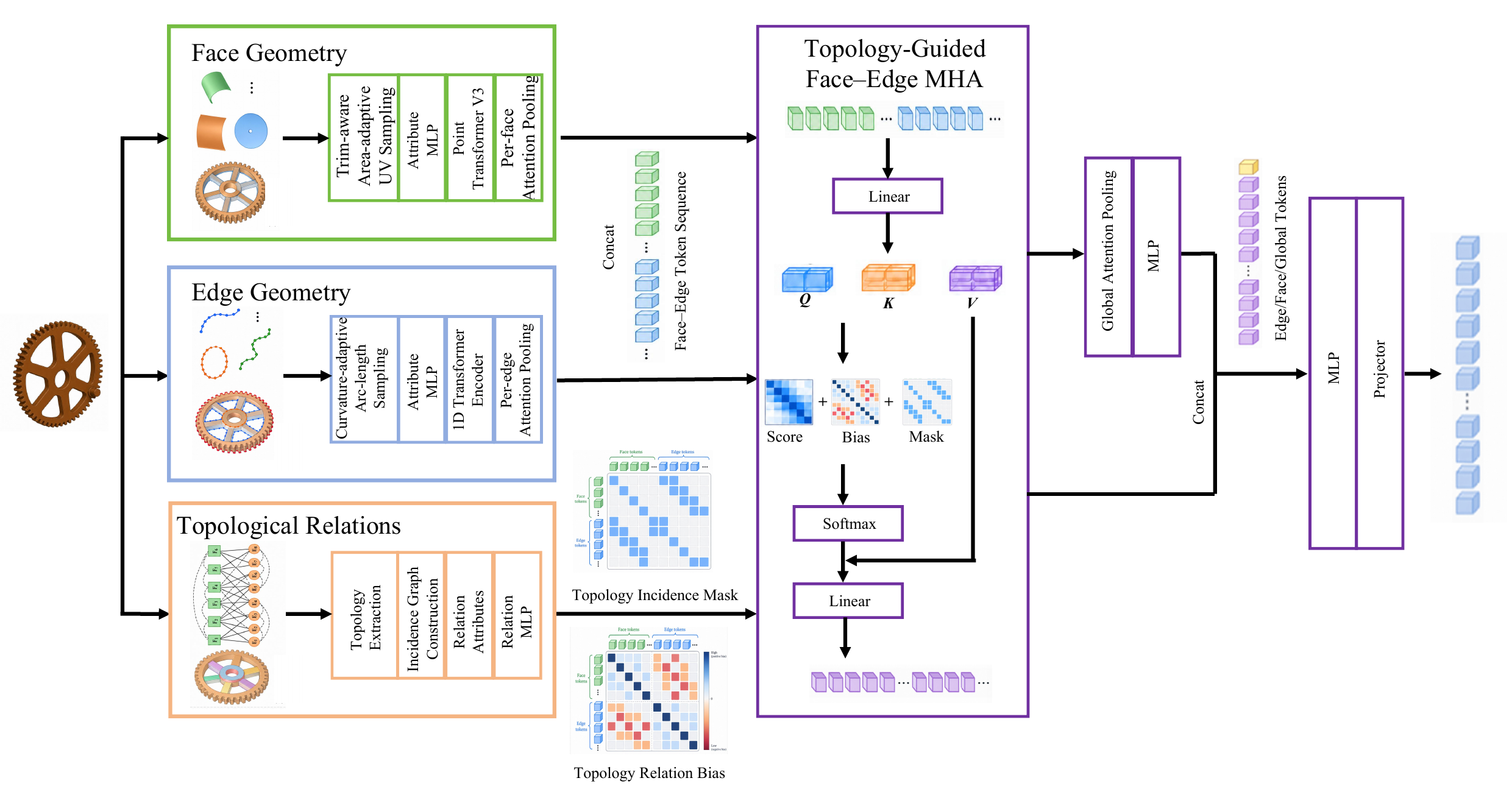}
\caption{\textbf{Topology-Aware BRep Encoder and Projector.}
Face and edge geometry, together with their topological relations, are encoded into tokens, refined by Topology-Guided Face--Edge MHA, and projected into the LLM embedding space by a lightweight projector.}
\label{fig:brep_encoder}
\end{figure*}

\subsection{BRepAssemblyLLM Architecture}
\label{sec:brepassemblyllm}

\subsubsection{Topology-Aware BRep Encoder and Projector}
\label{sec:brep_encoder}
The overall pipeline is shown in Fig.~\ref{fig:brep_encoder}. We represent each BRep as a heterogeneous face--edge graph
$\mathcal{G}=(\mathcal{F},\mathcal{E},\mathcal{C})$. For faces, we adopt trim-aware, area-adaptive UV sampling~\citep{jayaraman2021uvnet}, followed by an attribute MLP~\citep{lambourne2021brepnet}, Point Transformer V3~\citep{wu2024point}, and attention pooling to obtain local face tokens. This process captures fine-grained surface geometry while accounting for trimmed boundaries and variations in surface parameterization. For edges, curvature-adaptive sampling~\citep{miao2009curvature} is applied along the 3D curve, followed by an attribute MLP, a 1D Transformer, and attention pooling to obtain local edge tokens, preserving geometric details in high-curvature regions. These two branches independently encode surface and curve geometry before incorporating their topological relationships.

To incorporate BRep topology, face and edge tokens are concatenated and processed by stacked Topology-Guided Face--Edge MHA layers. The face--edge incidence graph defines a topology mask, while coedge orientation, loop membership, and edge convexity are encoded as head-wise relation biases through a relation MLP. For attention head $h$,
\begin{equation}
\mathbf{A}^{(h)}
=
\operatorname{Softmax}
\left(
\frac{\mathbf{Q}^{(h)}{\mathbf{K}^{(h)}}^{\top}}{\sqrt{d_h}}
+
\mathbf{B}_{\mathrm{rel}}^{(h)}
+
\mathbf{M}_{\mathrm{inc}}
\right),
\label{eq:topology_attention}
\end{equation}
where $\mathbf{B}_{\mathrm{rel}}^{(h)}$ is the topology relation bias and
$\mathbf{M}_{\mathrm{inc}}$ restricts attention to self-connections and incident face--edge pairs. The topology mask constrains feature interactions according to native BRep connectivity, while the relation biases distinguish different geometric and topological relationships. Stacking these layers enables bidirectional information exchange between connected entities and progressively captures higher-order topological context while preserving native entity identities. Topology-guided attention integrates neighboring face and edge features, enabling the encoder to distinguish similar mating entities through local topology. The topology-aware entity tokens are then aggregated by global attention pooling to obtain a part-level token $\mathbf{h}_{\mathrm{global}}$. The complete BRep token sequence for a generic part is
\begin{equation}
\mathbf{H}_{\mathcal{G}}
=
[
\mathbf{h}_{\mathrm{global}};
\mathbf{h}^{F}_{1};\ldots;\mathbf{h}^{F}_{|\mathcal{F}|};
\mathbf{h}^{E}_{1};\ldots;\mathbf{h}^{E}_{|\mathcal{E}|}
].
\label{eq:brep_tokens}
\end{equation}
We further add entity-type, native-index, and part-ID embeddings to preserve CAD-specific identities. The global token captures part-level geometric context, while individual face and edge tokens retain fine-grained information for entity-level reasoning. Finally, a lightweight MLP projector maps the BRep tokens into the LLM embedding space. The two input parts share the same encoder and projector, producing entity-grounded tokens for mating-entity selection and pose-parameter prediction.

\subsubsection{Backbone and CAD Executor}
\label{Backbone}
We adopt Qwen2.5-VL-3B~\citep{bai2025qwen25vl} as the LLM backbone without image inputs. The projected BRep features enter the LLM as continuous non-text token embeddings jointly processed with the assembly prompt. A constrained autoregressive entity decoder predicts the type-tagged mating pair. Conditioned on the selected pair, a lightweight probabilistic pose head acting on the LLM hidden state outputs the distribution parameters of the axial rotation, normalized offset, and binary flip (Sec.~\ref{sec:rl}). We compute $\mathbf T_{B\rightarrow A}$ from these pose parameters and the local entity frames using Eq.~\ref{eq:pose_composition}. A non-learnable CAD executor resolves the entity indices, fixes Part~A, and applies this transform to Part~B. The pretrained LLM backbone remains frozen, with the projector, LoRA adapters, and pose head updated in the stages specified below.

\subsection{Three-Stage Training Strategy}
\label{sec:understanding}
\begin{figure*}[t]
  \centering
  \includegraphics[width=1.0\linewidth]{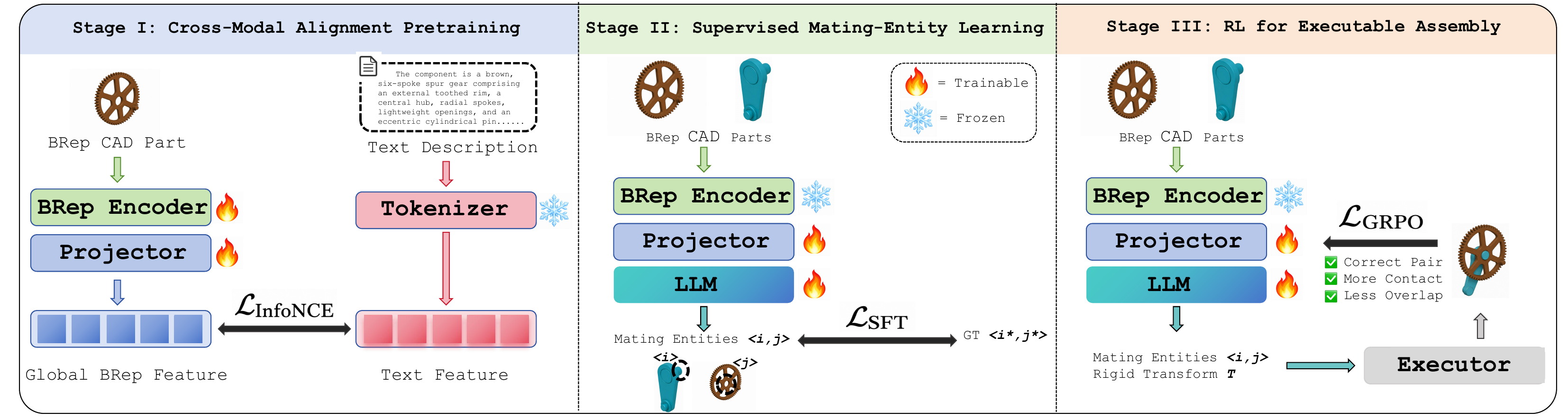}
  \caption{\textbf{Three-stage training strategy of \method.}
  Stage~I aligns BRep and text representations, Stage~II learns mating-entity selection, and Stage~III optimizes executable assembly using CAD-executor feedback. Flame and snowflake symbols denote trainable and frozen modules, respectively.}
  \label{fig:alignment_pretraining}
\end{figure*}

As shown in Fig.~\ref{fig:alignment_pretraining}, we train \method using a three-stage curriculum that progressively aligns BRep geometry with language, learns mating-entity selection, and optimizes the complete executable assembly action.

\subsubsection{Stage I: Cross-Modal Alignment Pretraining}
Stage~I aligns native BRep geometry with language before assembly supervision. Given paired BReps and descriptions
$\{(\mathcal{G}_k,d_k)\}_{k=1}^{N}$, the BRep encoder and LLM-space projector, followed by a trainable alignment head $\mathcal{W}_{\mathrm{align}}$, produce a normalized geometry embedding in the frozen text-encoder feature dimension:
\begin{equation}
\mathbf{h}_{b,k}
=
\operatorname{norm}\!\left(
\mathcal{W}_{\mathrm{align}}\!\left(\mathcal{P}\big(
\mathcal{E}^{\mathrm{global}}_{\mathrm{BRep}}(\mathcal{G}_k)
\big)\right)
\right),
\end{equation}
while a frozen text encoder produces:
\begin{equation}
\mathbf{h}_{t,k}
=
\operatorname{norm}\!\left(
\mathcal{E}_{\mathrm{text}}(d_k)
\right).
\end{equation}
Their similarity is:
\begin{equation}
s_{k\ell}
=
\frac{
\mathbf{h}_{b,k}^{\top}\mathbf{h}_{t,\ell}
}{\tau},
\end{equation}
where $\tau$ is the temperature. We optimize the BRep encoder, LLM-space projector, and alignment head using symmetric InfoNCE:
\begin{align}
\mathcal{L}_{b\rightarrow t}
&=
-\frac{1}{N}
\sum_{k=1}^{N}
\log
\frac{\exp(s_{kk})}
{\sum_{\ell=1}^{N}\exp(s_{k\ell})},
\\
\mathcal{L}_{t\rightarrow b}
&=
-\frac{1}{N}
\sum_{k=1}^{N}
\log
\frac{\exp(s_{kk})}
{\sum_{\ell=1}^{N}\exp(s_{\ell k})},
\\
\mathcal{L}_{\mathrm{align}}
&=
\frac{1}{2}
\left(
\mathcal{L}_{b\rightarrow t}
+
\mathcal{L}_{t\rightarrow b}
\right).
\label{eq:alignment_loss}
\end{align}
This stage aligns the geometry representation with text while the alignment head resolves any feature-dimension mismatch. Stage I uses paired BReps and text descriptions from UniCAD~\cite{chen2026unicadunifiedbenchmarkuniversal} to learn semantic geometric features before assembly supervision. The alignment head is discarded before Stage~II; the LLM-space projector is retained.

\subsubsection{Stage II: Supervised Mating-Entity Learning}
\label{sec:sft}
Stage~II teaches the LLM to select native mating entities from the type-tagged candidate space in Eq.~\ref{eq:joint_graph}. The BRep encoder is frozen, while the LLM-space projector and LoRA adapters are updated. For a ground-truth pair $p^\star=(\tau^\star,i^\star,j^\star)$, let $\mathbf u^\star=\mathbf u(p^\star)$ be its token sequence. Supervised fine-tuning minimizes
\begin{equation}
\mathcal L_{\mathrm{SFT}}=-\sum_{r=1}^{|\mathbf u^\star|}
\log P_\psi\!\left(u_r^\star\mid
\mathbf u_{<r}^\star,\mathbf H_A,\mathbf H_B,\mathbf q\right).
\label{eq:sft_loss}
\end{equation}
At each step, the decoder masks tokens that would produce an invalid entity type or index. Stage~II supervises the entity identity only; the pose-parameter policy is initialized in Stage~III. 

\subsubsection{Stage III: CAD-guided GRPO}
\label{sec:rl}
Stage~III optimizes the complete executable action $a=(p,\theta,d,f)$, starting from the entity-selection checkpoint of Stage~II. Let $x=(\mathbf H_A,\mathbf H_B,\mathbf q)$ be the model input. The joint mixed discrete--continuous policy factorizes as
\begin{equation}
\begin{aligned}
\pi_\psi(a\mid x)
&=\pi_\psi(p\mid x)\,
\pi_\psi(\theta,d,f\mid x,p),\\
\pi_\psi(\theta,d,f\mid x,p)
&=\mathcal N(\theta;\mu_\theta,\sigma_\theta^2)\\
&\quad{}\times
\mathcal N(d;\mu_d,\sigma_d^2)\,
\operatorname{Bern}(f;q_f).
\end{aligned}
\label{eq:joint_policy}
\end{equation}
The constrained autoregressive entity decoder models $\pi_\psi(p\mid x)$. A lightweight pose head conditioned on the selected pair outputs $\mu_\theta,\sigma_\theta,\mu_d,\sigma_d$, and $q_f$. Both sampled continuous values and the flip bit have tractable log-probabilities for policy optimization. The sampled rotation $\theta\in\mathbb R$ is passed directly to $\mathbf R_z(\theta)$, which is periodic, without clipping the sampled value or modifying its likelihood. We convert the normalized offset $d$ to CAD length units as $sd$ when computing the transform in Eq.~\ref{eq:pose_composition}.

\textbf{Policy initialization and rollout.}
The pose head starts without pose supervision. The final layer of the pose head is initialized with zero weights and biases corresponding to $\mu_\theta=\mu_d=0$, $\log\sigma_\theta=\log(\pi/2)$, $\log\sigma_d=\log(0.03)$, and a zero flip logit ($q_f=0.5$), while the entity policy inherits the supervised Stage~II weights. During GRPO training, each input independently yields a group of $G=8$ \emph{complete} actions
\begin{equation}
\hat a_k=(\hat p_k,\hat\theta_k,\hat d_k,\hat f_k),
\qquad k=1,\ldots,G,
\label{eq:rl_rollout}
\end{equation}
where the entity pair may differ across candidates. For each valid action, we compute $\hat{\mathbf T}_{B\rightarrow A}\in\mathrm{SE}(3)$ using Eq.~\ref{eq:pose_composition} and apply it in the CAD kernel. The method uses neither pose-label supervision nor iterative geometric search. At inference, a single run of the constrained decoder yields $\hat p$. The pose head predicts the rotation and offset means $\mu_\theta,\mu_d$ and the flip probability for that pair. We use the two means and the more probable flip to compute the transform in the same local frames. Geometry-based frame extraction and the same validity checks are performed during both training and inference.

% \textbf{Initial rollout diagnostic.}
% To examine the geometric learning signal independently of pair-selection errors, a diagnostic uses 200 examples with known valid ground-truth mating pairs and draws eight initial pose candidates per example before the first GRPO update (1,600 candidate assemblies). This \emph{pair-conditioned diagnostic} is separate from the complete-action sampling of Eq.~\ref{eq:rl_rollout}. We report the fraction of groups with non-negligible within-group geometric reward variation, the fraction containing at least one valid surface-contact pose, the fraction containing at least one interpenetrating pose, and the invalid-action rate. For valid candidates, we define the geometric score as $g=\lambda_c C_{\mathrm{contact}}-\lambda_o C_{\mathrm{overlap}}$. A group is counted as reward-diverse only if at least two candidates are valid and $\operatorname{Std}(g_1,\ldots,g_{n_{\mathrm{valid}}})>10^{-3}$; this threshold must be checked against the actual CAD numerical noise.

\textbf{Geometric reward.}
The executor keeps Part~A fixed and transforms Part~B into $\hat B$. The contact term uses surface samples $\mathcal P_A$ and $\mathcal P_{\hat B}$ and signed distances to the opposite solid. To provide a graded signal even near, but not exactly at, contact, we use the normalized proximity score
\begin{equation}
\begin{aligned}
C_{\mathrm{contact}}=\frac{1}{2}\Bigg[&
\frac{1}{|\mathcal P_A|}\sum_{\mathbf x\in\mathcal P_A}
\exp\!\left(-\frac{|\mathrm{SDF}_{\hat B}(\mathbf x)|}{\sigma_c}\right)\\
+&\frac{1}{|\mathcal P_{\hat B}|}
\sum_{\mathbf x\in\mathcal P_{\hat B}}
\exp\!\left(-\frac{|\mathrm{SDF}_A(\mathbf x)|}{\sigma_c}\right)
\Bigg],
\end{aligned}
\label{eq:contact_reward}
\end{equation}
where $\sigma_c=10^{-2}s$ and $s$ is the native-unit scale from Sec.~\ref{sec:formulation}.
% For the \emph{diagnostic} contact rate, a candidate is considered to have valid surface contact when at least one sampled opposite-surface distance is below $\epsilon_c=10^{-3}s$ and its normalized overlap does not exceed $10^{-3}$.
The overlap penalty is the normalized intersection volume
\begin{equation}
C_{\mathrm{overlap}}=
\frac{\mathrm{Vol}(A\cap\hat B)}
{\min\{\mathrm{Vol}(A),\mathrm{Vol}(B)\}},
\label{eq:overlap_reward}
\end{equation}
computed by the CAD kernel. Both terms lie in $[0,1]$ for valid solids.

Two surfaces can remain close as one part begins to penetrate the other. The absolute distances in the contact term can therefore be small for both a close fit and a shallow penetration. The overlap term distinguishes these placements by measuring how much solid volume they share. Dividing by the smaller part's volume expresses the overlap as the fraction of that part embedded in its partner.
% The hard diagnostic contact criterion is not confused with the soft proximity reward. Interpenetration is diagnosed when $C_{\mathrm{overlap}}>10^{-3}$; the threshold is specified relative to the smaller part volume.

The total reward is
\begingroup
\footnotesize
\begin{equation}
R(\hat a)=
\begin{cases}
-2, & \text{invalid action},\\
-1, & \hat p\neq p^\star,\\
1+\beta_r\tanh\!\left(\lambda_c C_{\mathrm{contact}}
-\lambda_o C_{\mathrm{overlap}}\right),
& \hat p=p^\star,\ \text{valid}.
\end{cases}
\label{eq:assembly_reward}
\end{equation}
\endgroup

where $\lambda_c=5$, $\lambda_o=50$, and $\beta_r=0.5$. Invalid actions include out-of-range or inconsistent entity identifiers, unsupported or degenerate mating axes, non-finite pose parameters, failed rigid-transform checks, and CAD execution failures. For a valid correct pair the reward lies in $(0.5,1.5)$, above the incorrect-pair reward of $-1$ and the invalid-action reward of $-2$. Geometric rewards are evaluated only for valid actions with correctly identified mating entities; this preserves the entity-selection objective while ranking different physically plausible poses.

\textbf{Group-relative policy optimization (GRPO).}
For each sampled group, let $R_k=R(\hat a_k)$ and define the group-relative advantage:
\begin{equation}
\hat A_k=
\frac{R_k-\bar R}
{\mathrm{Std}(R_1,\ldots,R_G)+\epsilon_A},
\qquad \bar R=\frac{1}{G}\sum_{k=1}^{G}R_k,
\label{eq:grpo_adv}
\end{equation}
where $\epsilon_A>0$ stabilizes groups with nearly identical rewards. Let $\psi_{\mathrm{old}}$ denote the rollout policy, $\pi_{\mathrm{ref}}$ the frozen reference policy, and $r_k(\psi)=\pi_\psi(\hat a_k\mid x)/\pi_{\psi_{\mathrm{old}}}(\hat a_k\mid x)$ the ratio of joint action probabilities (including the entity-token and pose-parameter log-probabilities). The clipped GRPO objective is:
\begin{equation}
\begin{aligned}
&\mathcal J_{\mathrm{GRPO}}(\psi)\\
&=\mathbb E\Bigg[\frac{1}{G}\sum_{k=1}^{G}
\min\Big( r_k(\psi)\hat A_k,\\
&\qquad\operatorname{clip}\big(r_k(\psi),1-\varepsilon,1+\varepsilon\big)\hat A_k\Big)\\
&\qquad-\beta_{\mathrm{KL}}\,\widehat D_{\mathrm{KL}}
\Bigg],
\end{aligned}
\label{eq:grpo_objective}
\end{equation}
where $\varepsilon$ is the probability-ratio clipping range and $\widehat D_{\mathrm{KL}}$ estimates the divergence between $\pi_\psi$ and $\pi_{\mathrm{ref}}$. Groups with constant rewards have zero advantage and do not contribute a reward-gradient signal. The BRep encoder and pretrained LLM backbone are frozen; the LLM-space projector, LoRA adapters, and pose head are updated. The executor is non-differentiable and is used solely for geometric evaluation during training and for assembly execution at inference.

\section{Experiments}
\label{sec:experiments}

\subsection{Benchmark and Protocol}
\label{sec:dataset}
We evaluate BRepAssemblyLLM on the Fusion 360 Gallery
assembly benchmark~\cite{willis2022joinable},
which comprises two interrelated subsets: Assembly Data,
containing 8,251 assemblies and 154,468 individual parts,
and Joint Data, containing 32,148 joints defined between
23,029 distinct parts. Our experiments focus on pairwise
CAD assembly using the Joint Data. To ensure fair
comparisons, we adopt the same training, validation, and
test splits as JoinABLe~\cite{willis2022joinable}.

\subsection{Implementation Details}
\label{sec:Implementation}
We train on four NVIDIA A800 80\,GB GPUs. The Qwen2.5-VL-3B backbone~\citep{bai2025qwen25vl} takes no image inputs and its base weights remain frozen. We use LoRA~\citep{hu2021lora} with rank 16, $\alpha=32$, and dropout $0.05$. Stage~I uses a frozen CLIP text encoder~\citep{radford2021clip} and trains for 200 epochs with AdamW (learning rate $10^{-4}$, weight decay $0.01$, batch size 128). Stage~II trains the projector and LoRA adapters for 100 epochs at $10^{-4}$ and $2\times10^{-5}$, respectively, with batch size 32. Stage~III runs GRPO at learning rate $10^{-5}$ for the projector and pose head and learning rate $5\times10^{-6}$ for LoRA.

\subsection{Baselines and Metrics}
\label{sec:metrics}
\textbf{Connectivity Prediction.}
We evaluate top-1 connectivity over the face--face and edge--edge pairs in $\mathcal{J}_{AB}$ (Eq.~\ref{eq:joint_graph}). We score the top-ranked pair against the benchmark's ground-truth joint labels, which include entities that define the same joint axis~\citep{willis2022joinable}.
The published baselines include B-Dense and B-Discrete, adapted from ANCSH~\citep{li2020category} and Shape2Motion~\citep{wang2019shape2motion}, and B-Grid, adapted from UV-Net~\citep{jayaraman2021uvnet}. Willis et al.~\citep{willis2022joinable} also report a CAD expert's accuracy on 100 examples in Fusion~360.
We evaluate the image-and-text LLMs~\citep{bai2025qwen25vl,wang2025internvl3,lu2024deepseekvl,liu2023llava} and the point-cloud LLMs~\citep{xu2024pointllm,qi2024shapellm} on a randomly sampled subset of 100 test examples. A response must unambiguously identify the mating entities to receive credit.

\textbf{Pose Prediction.} Following the JoinABLe evaluation protocol~\citep{willis2022joinable}, we sample 4,096 surface points per part and compute the scale-normalized, symmetric Chamfer distance (CD) between the predicted and reference assemblies. For each test pair, we take the minimum CD over its annotated poses and report the mean of these minima across the test set. A joint with rotational or sliding freedom may admit other valid placements, so CD measures agreement with the recorded assemblies~\citep{willis2022joinable}. The baselines are B-Pose, adapted from Huang et al.~\citep{huang2020dynamic}, and JoinABLe with and without geometric search~\citep{willis2022joinable}.

\subsection{Experimental Results}
\label{sec:results_connectivity}
\textbf{Assembly Connectivity Accuracy.}
\method achieves $89.61\%$ top-1 accuracy, compared with the published $79.53\%$ for JoinABLe and $71.39\%$ for B-Heuristic (Table~\ref{tab:joint_acc}). The benchmark accepts geometrically equivalent labels, such as a cylindrical face and its circular boundary when both define the annotated joint axis~\citep{willis2022joinable}. Under this criterion, \method nearly halves the fraction of part pairs for which the first proposal misses the intended axis, from $20.47\%$ for JoinABLe to $10.39\%$.

On our separate 100-example subset, the image-and-text LLMs identify the mating entities in 26--41 cases. PointLLM and ShapeLLM do so in 45 and 51 cases, respectively. Even with point-cloud input, the best of these six models identifies an unambiguous mating pair in only about half the examples, illustrating the difficulty of grounding its response in specific CAD entities.

\textbf{Rigid Pose Prediction.}
Table~2 evaluates rigid pose prediction performance using Chamfer Distance (CD). BRepAssemblyLLM achieves the lowest CD of $0.0321$, significantly outperforming all baselines. Compared with B-Pose, JoinABLe, and JoinABLe+Search, it reduces CD by $54.14\%$, $48.80\%$, and $44.66\%$, respectively. These results demonstrate that LLMs can effectively understand the geometric and topological information encoded in native BRep representations and leverage this information for accurate rigid pose prediction, while reinforcement learning further improves the accuracy and geometric plausibility of the predicted transformations. More importantly, BRepAssemblyLLM overcomes the limitations of existing LLMs in directly processing native BRep representations and predicting executable rigid transformations, enabling end-to-end prediction from native CAD geometry to assembly poses.

\begin{table}[t]
  \centering
  \caption{Top-1 joint connectivity accuracy on Fusion~360 Gallery. $^\dagger$ denotes results reported by Willis et al.~\citep{willis2022joinable}.}
  \label{tab:joint_acc}
  \begin{tabular}{@{}lcc@{}}
    \toprule
    Method & Input & Acc. (\%) $\uparrow$ \\
    \midrule
    Human CAD Expert$^\dagger$~\citep{willis2022joinable} & CAD & 80.00 \\
    LLaVA-7B~\citep{liu2023llava} & Image + Text & 26.00 \\
    InternVL3.5-8B~\citep{wang2025internvl3}  & Image + Text & 30.00 \\
    Qwen2.5-VL-7B~\citep{bai2025qwen25vl} & Image + Text & 36.00 \\
    DeepSeek-VL-7B~\citep{lu2024deepseekvl} & Image + Text & 41.00 \\
    B-Discrete$^\dagger$~\citep{wang2019shape2motion} & Point Cloud & 4.28\\
    B-Dense$^\dagger$~\citep{li2020category} & Point Cloud & 10.59 \\
    PointLLM-7B~\citep{xu2024pointllm} & Point Cloud & 45.00 \\
    ShapeLLM-7B~\citep{qi2024shapellm} & Point Cloud & 51.00 \\
     B-Random$^\dagger$~\citep{willis2022joinable} & BRep &  21.55 \\
    B-Grid$^\dagger$~\citep{jayaraman2021uvnet} & BRep & 65.21 \\
    B-Heuristic$^\dagger$~\citep{willis2022joinable} & BRep & 71.39 \\
    JoinABLe$^\dagger$~\citep{willis2022joinable} & BRep & 79.53 \\
     \midrule
    \method &  BRep & \textbf{89.61} \\
    \bottomrule
  \end{tabular}
\end{table}

\begin{table}[t]
  \centering
  \caption{Mean pose Chamfer distance on Fusion~360 Gallery. Baseline values are from Willis et al.~\citep{willis2022joinable}.}
  \label{tab:pose_cd}
  \begin{tabular}{@{}lcc@{}}
    \toprule
    Method &  Input & CD $\downarrow$ \\
    \midrule
    B-Pose & Point Cloud & 0.0700 \\
    JoinABLe & BRep & 0.0627 \\
    JoinABLe+Search & BRep & 0.0580 \\
    \midrule
    \method & BRep & \textbf{0.0321} \\
    \bottomrule
  \end{tabular}
\end{table}

\subsection{Ablation Studies}
\label{sec:ablation}

\begin{table}[t]
  \centering
  \caption{Ablation studies on Fusion~360 Gallery test set.}
  \label{tab:ablation}
  \footnotesize
  \setlength{\tabcolsep}{3.5pt}
  \begin{tabular}{@{}clcccccc@{}}
    \toprule
    ID & Configuration & Encoder & Align. & SFT & RL
       & Acc. (\%) $\uparrow$ & CD $\downarrow$ \\
    \midrule
\#1 & Zero-shot
    & UV-Net & -- & -- & --
    & 30.00 & -- \\
\#2 & SFT only
    & UV-Net & -- & \checkmark & --
    & 85.29 & -- \\
\#3 & SFT + RL
    & UV-Net& -- & \checkmark & \checkmark
    & 86.80 & 0.0401 \\
\#4 & Align. + SFT
    & UV-Net & \checkmark & \checkmark & --
    & 85.87 & -- \\
\#5 & Three-Stage
    & UV-Net & \checkmark & \checkmark & \checkmark
    & 86.98 & 0.0395 \\
\#6 & SFT only
    & Ours & -- & \checkmark & --
    & 86.33 & -- \\
\#7 & Align. + SFT
    & Ours & \checkmark & \checkmark & --
    & 87.48 & -- \\
\#8 & Full model
    & Ours & \checkmark & \checkmark & \checkmark
    & \textbf{89.61} & \textbf{0.0321} \\
\bottomrule
  \end{tabular}
\end{table}

\begin{figure*}[t]
  \centering
  \includegraphics[width=0.92\linewidth]{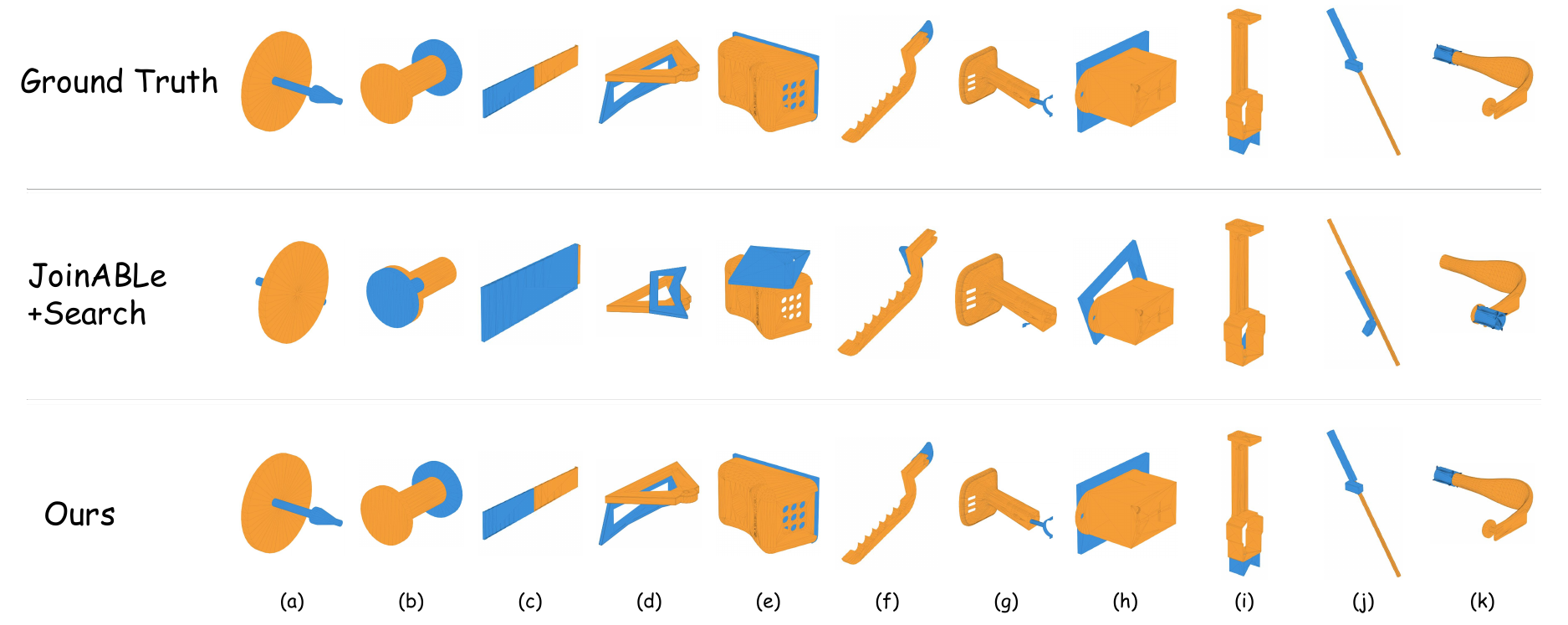}
  \caption{Qualitative comparison on CAD assembly. From top to bottom, the rows show Fusion~360 Gallery reference assemblies, JoinABLe predictions, and \method predictions. Yellow and blue denote the BReps of Part~A and Part~B, respectively.}
  \vspace{-3mm}
  \label{fig:Qualitative Results.}
\end{figure*}

\textbf{Effect of the training stages.} With UV-Net, supervised fine-tuning raises connectivity accuracy from $30.00\%$ to $85.29\%$ (Table~\ref{tab:ablation}, \#1 vs.\ \#2), the largest gain among the training stages. With supervised fine-tuning, alignment pretraining improves connectivity by $0.58$ percentage points for UV-Net (\#2 vs.\ \#4) and $1.15$ points for our encoder (\#6 vs.\ \#7). Adding GRPO to the aligned model with our encoder yields a further $2.13$-point gain (\#7 vs.\ \#8). Entity supervision accounts for most of the initial gain, and training on complete assembly actions further improves which entities the policy selects.

\textbf{Effect of the BRep encoder.} Replacing UV-Net with our encoder raises connectivity accuracy under every matched training schedule. The gains are $1.04$ percentage points with SFT alone (\#2 vs.\ \#6), $1.61$ with alignment and SFT (\#4 vs.\ \#7), and $2.63$ with all three stages (\#5 vs.\ \#8). In the last comparison, mean CD also falls from $0.0395$ to $0.0321$. The encoder thus improves mating-entity selection even before pose training. With the fully trained policy, its advantage is also visible in the final assembled geometry, where CD reflects both the choice of entities and their relative placement.

\subsection{CAD Assembly Visualization}
Figure~\ref{fig:Qualitative Results.} compares the predicted assemblies with the ground truth. In (c), JoinABLe incorrectly overlaps the two parts, whereas our method accurately recovers their end-to-end arrangement. In (e) and (h), JoinABLe exhibits noticeable orientation and positional errors, while our method correctly aligns the plates with their corresponding components. In (k), JoinABLe attaches the blue connector to the wrong end of the curved part, whereas our method accurately restores the intended attachment location. These results highlight the advantage of our geometry-conditioned LLM in jointly reasoning about mating-entity selection and relative pose. By leveraging topology-aware BRep features and unified assembly-action prediction, \method better captures the geometric relationships between parts, producing more accurate and geometrically consistent assemblies than JoinABLe.
\section{Conclusion}
\label{sec:conclusion}
\method takes two native BReps and proposes a joint that a CAD designer can inspect. The selected face or edge on each part identifies where the parts mate, and the resulting rigid transform places the two parts in the proposed pose. The CAD kernel also uses the original solids during training. For a correctly selected pair, it scores candidate placements by surface proximity and overlap. This allows the pose head to learn without annotated transforms. On Fusion~360 Gallery, the model improves both mating-entity accuracy and pose alignment over JoinABLe. The encoder ablation shows that the choice of entity encoder affects both outcomes even when the training schedule is held fixed.
\paragraph{Limitations and future work.}
Our pose parameterization requires mating entities with a well-defined axis, and the geometric reward can leave the intended pose ambiguous. For example, a shaft may fit inside a bore at several insertion depths with similar contact and overlap. An insertion-depth constraint or a joint limit could distinguish placements that the current reward scores similarly. Extending the method to multi-part assembly introduces a further constraint. A placement that fits the selected partner may collide with a third part already in place, so the executor would need to evaluate each action in the context of the partial assembly.

{
  \small
  \bibliographystyle{ieeenat_fullname}
  \bibliography{main}
}

\clearpage
\appendix
\numberwithin{equation}{section}
\numberwithin{figure}{section}
\numberwithin{table}{section}
\section*{Supplementary Material}
\section{Additional Details of the BRep Encoder}
\label{supp:brep_encoding}

\textbf{BRep Representation.}
Unlike point clouds and meshes, boundary representations (BReps) explicitly preserve both the precise geometry and native topology of CAD models. We employ a topology-aware BRep encoder to extract geometric and structural information from native CAD entities. Specifically, each CAD part is represented as a heterogeneous face--edge graph
$\mathcal{G}=(\mathcal{F},\mathcal{E},\mathcal{C})$,
where $\mathcal{F}=\{f_i\}_{i=1}^{N_F}$ and
$\mathcal{E}=\{e_j\}_{j=1}^{N_E}$ denote the sets of faces and edges, respectively, and $\mathcal{C}$ represents their topological incidence relationships. Each face is associated with a parametric surface and its trimmed domain, while each edge is represented by a parametric curve and its connectivity information. This representation enables the encoder to capture continuous geometric properties while preserving the native entity identities required for subsequent CAD assembly.

\textbf{Geometry Sampling and Feature Extraction.}
To obtain neural representations from continuous BRep geometry, we separately sample geometric information from faces and edges. For each face, we adopt trim-aware, area-adaptive UV sampling~\citep{jayaraman2021uvnet}. Given a parametric surface $\mathbf{S}_i(u,v)$ defined over its trimmed parameter domain $\Omega_i$, the sampled surface points are expressed as
\begin{equation}
\mathcal{P}_i^F =
\left\{
\mathbf{S}_i(u_k,v_k)
\mid
(u_k,v_k)\in\Omega_i
\right\}_{k=1}^{n_i},
\label{supp:face_sampling}
\end{equation}
where $n_i$ denotes the number of sampled points for face $i$. The sampling procedure accounts for surface area and trimmed boundaries, ensuring that the sampled points lie within the valid face domain. Surface normals and analytic attributes are further extracted from the underlying CAD geometry.

For each edge, we employ curvature-adaptive sampling~\citep{miao2009curvature} along its parametric curve. Given an edge curve $\mathbf{C}_j(t)$, the sampled points are represented as
\begin{equation}
\mathcal{P}_j^E =
\left\{
\mathbf{C}_j(t_k)
\right\}_{k=1}^{m_j},
\label{supp:edge_sampling}
\end{equation}
where $m_j$ denotes the number of sampled points. The sampling density is increased in regions with higher curvature to preserve important geometric variations. In addition to point coordinates, we extract tangent directions, curvature, curve types, and other available analytic attributes. These geometric samples serve only as neural representations, while the original BRep entities remain unchanged for CAD execution.

\textbf{Face Geometry Encoding.}
The face encoding branch is designed to capture local surface geometry and structural characteristics. For each sampled face, we construct point-wise features by combining spatial coordinates, oriented surface normals, surface types, and geometric attributes. Following the attribute encoding strategy of BRepNet~\citep{lambourne2021brepnet}, these features are first transformed using a multilayer perceptron (MLP). We then employ Point Transformer V3~\citep{wu2024point} to model geometric relationships among the sampled surface points. The resulting point features are aggregated through attention pooling to obtain a compact face-level representation:
\begin{equation}
\mathbf{h}_{i}^{F}
=
\operatorname{AttnPool}
\left(
\operatorname{PTv3}
\left(
\operatorname{MLP}_{F}
(\mathbf{X}_{i}^{F})
\right)
\right),
\label{supp:face_encoding}
\end{equation}
where $\mathbf{X}_{i}^{F}$ denotes the geometric feature sequence of face $i$. By combining local surface information with attention-based feature aggregation, the face encoder produces discriminative representations of different surface structures, including planar, cylindrical, conical, and curved regions.

\textbf{Edge Geometry Encoding.}
The edge encoding branch complements face features by capturing curve geometry and boundary information. For each edge, we construct a sequence of geometric attributes, including sampled coordinates, oriented tangents, curvature, and curve types. These features are first projected through an attribute MLP and subsequently processed by a one-dimensional Transformer to model geometric dependencies along the edge curve. Attention pooling is then employed to generate the edge-level representation:
\begin{equation}
\mathbf{h}_{j}^{E}
=
\operatorname{AttnPool}
\left(
\operatorname{Transformer}_{1D}
\left(
\operatorname{MLP}_{E}
(\mathbf{X}_{j}^{E})
\right)
\right),
\label{supp:edge_encoding}
\end{equation}
where $\mathbf{X}_{j}^{E}$ represents the sampled geometric features of edge $j$. The curvature-adaptive sampling strategy enables the encoder to preserve important boundary variations, while the Transformer captures contextual information along the curve. The face and edge branches therefore provide complementary representations of surface geometry and boundary structures.

\textbf{Topology-Guided Face--Edge Attention.}
Although the two geometric branches capture local surface and curve information, independently encoded entities do not explicitly represent their topological relationships. To incorporate native BRep connectivity, we concatenate the face and edge tokens and process them through stacked topology-guided face--edge multi-head attention layers.

Specifically, we construct an incidence-based attention mask from the face--edge graph. The mask permits self-attention and interactions between incident face--edge pairs, while suppressing interactions between unrelated entities. Furthermore, we introduce topology relation biases derived from coedge orientation, loop membership, and edge convexity to characterize the structural relationships between connected entities.

For attention head $h$, the topology-guided attention weights are computed as
\begin{equation}
\mathbf{A}^{(h)}
=
\operatorname{Softmax}
\left(
\frac{
\mathbf{Q}^{(h)}
{\mathbf{K}^{(h)}}^{\top}
}{
\sqrt{d_h}
}
+
\mathbf{B}_{\mathrm{rel}}^{(h)}
+
\mathbf{M}_{\mathrm{inc}}
\right),
\label{supp:topology_attention}
\end{equation}
where $\mathbf{Q}^{(h)}$ and $\mathbf{K}^{(h)}$ denote the query and key matrices, respectively, $d_h$ is the dimension of each attention head, $\mathbf{B}_{\mathrm{rel}}^{(h)}$ represents the topology relation bias, and $\mathbf{M}_{\mathrm{inc}}$ denotes the incidence-based attention mask. Specifically, the mask is defined as
\begin{equation}
\mathbf{M}_{\mathrm{inc}}(u,v)=
\begin{cases}
0, & u=v \text{ or } (u,v)\in\mathcal{C},\\
-\infty, & \text{otherwise}.
\end{cases}
\label{supp:incidence_mask}
\end{equation}
Here, $\mathcal{C}$ is interpreted as the bidirectional incidence relation between face and edge tokens.

The topology relation biases are generated by a learnable relation MLP using the corresponding topological attributes. This mechanism enables connected faces and edges to exchange geometric information while preserving the native incidence structure. By stacking multiple attention layers, the encoder progressively captures higher-order topological context through multi-hop information propagation.

For example, a cylindrical bore and a conical countersink may exhibit similar circular boundaries. However, their surrounding surface geometry and topological relationships are different. Topology-guided attention integrates information from neighboring faces and edges, enabling the encoder to distinguish geometrically similar entities based on their local structural context. Such topology-aware representations are particularly important for identifying mating entities in CAD assembly.

\textbf{Global Representation and LLM Projection.}
After topology-guided feature interaction, the encoder produces refined representations for all native faces and edges. We further aggregate these entity-level features through global attention pooling to obtain a part-level representation $\mathbf{h}_{\mathrm{global}}$. The resulting BRep token sequence is constructed as
\begin{equation}
\mathbf{H}_{\mathcal{G}}
=
\left[
\mathbf{h}_{\mathrm{global}};
\mathbf{h}_{1}^{F};
\ldots;
\mathbf{h}_{N_F}^{F};
\mathbf{h}_{1}^{E};
\ldots;
\mathbf{h}_{N_E}^{E}
\right].
\label{supp:brep_tokens}
\end{equation}

We additionally incorporate entity-type embeddings, native-index embeddings, and part-ID embeddings to preserve CAD-specific entity information. The global token captures the overall geometric and structural characteristics of the part, while individual face and edge tokens retain fine-grained information required for entity-level reasoning.

Finally, a lightweight MLP projector maps the BRep representations into the hidden space of the shared LLM:
\begin{equation}
\mathbf{E}_{\mathcal{G}}
=
\mathcal{P}_{\mathrm{BRep}}
\left(
\mathbf{H}_{\mathcal{G}}
\right)
\in
\mathbb{R}^{
(1+N_F+N_E)\times d_{\mathrm{model}}
},
\label{supp:brep_projection}
\end{equation}
where $d_{\mathrm{model}}=2048$ denotes the hidden dimension of the LLM. The projected tokens are integrated with textual instructions to support geometric understanding and assembly reasoning.

\textbf{Native Entity Identity Preservation.}
A key requirement of CAD assembly is that the predicted mating entities must correspond to valid faces or edges in the original CAD models. Therefore, we preserve the native entity identities throughout the encoding process. Each face and edge token maintains an explicit correspondence to its original CAD entity index, ensuring that the LLM predictions can be mapped back to the underlying BRep geometry.

Importantly, geometric sampling and feature extraction do not modify the native BRep topology. The sampled point indices are used only within the geometric encoding branches and are not treated as entity identifiers. The face--edge incidence structure remains associated with the original CAD entities, allowing the predicted mating pairs to be directly interpreted by the CAD executor.

For CAD assembly, Parts A and B are processed using the same BRep encoder and projector with shared parameters. The resulting geometry-aware and topology-aware tokens are provided to the LLM, which predicts the mating entities using their native indices. The selected entities are subsequently used for relative pose estimation and rigid transformation execution. In this way, the proposed BRep encoder establishes a consistent connection between continuous CAD geometry, native topology, and language-based assembly reasoning.

% \section{Training Hyperparameters}
% \label{supp:training_hyperparameters}

% We implement BRepAssemblyLLM in PyTorch and train
% the model on four NVIDIA A800 GPUs, each equipped
% with 80\,GB of memory. We adopt Qwen2.5-VL-3B as
% the frozen LLM backbone and employ LoRA for
% parameter-efficient fine-tuning. All three stages
% use AdamW with BF16 mixed precision and cosine
% learning rate scheduling. The proposed training
% and model hyperparameters are summarized in
% Tables~\ref{tab:supp_training_config}
% and~\ref{tab:supp_model_config}, respectively.

% The proposed configuration adopts a larger effective
% batch size for contrastive pretraining and lower
% learning rates for subsequent assembly fine-tuning.
% During GRPO, each optimization batch contains
% 32 prompts, with eight complete assembly actions
% sampled per prompt, resulting in 256 candidate
% actions. The pose head uses a relatively higher
% learning rate to facilitate learning from geometric
% rewards, while the pretrained geometric and
% language representations remain frozen.

\section{Additional Details of Model Inputs, Outputs, and Prompts}
\label{supp:input_output}

This section provides detailed descriptions of the input
representations, output formats, and assembly instructions
used in BRepAssemblyLLM. Given two unassembled CAD parts
represented by native boundary representations (BReps),
our framework predicts a complete assembly action
consisting of mating-entity selection and relative pose
estimation. Specifically, a topology-aware BRep encoder
extracts geometric and structural features from both
parts, which are projected into the LLM embedding space
for assembly reasoning. The LLM identifies the mating
entities using their native CAD indices, while a
lightweight probabilistic pose head predicts the relative
placement conditioned on the selected entities.
Finally, a CAD executor converts the predicted action
into a rigid transformation and applies it to obtain
the assembled geometry.

\subsection{Model Input Representation}

\textbf{Native BRep Inputs.}
Given two CAD parts A and B, each part is represented
as a heterogeneous face--edge graph:
\begin{equation}
\mathcal{G}_k =
(\mathcal{F}_k,\mathcal{E}_k,\mathcal{C}_k),
\qquad k\in\{A,B\},
\label{supp:input_brep}
\end{equation}
where $\mathcal{F}_k$ and $\mathcal{E}_k$ denote
the sets of native faces and edges, respectively,
and $\mathcal{C}_k$ represents their topological
incidence relationships.

Unlike point clouds or polygonal meshes, native
BReps explicitly preserve both continuous geometric
information and topological connectivity. Each face
is associated with a parametric surface and its
trimmed domain, while each edge is represented by
a parametric curve and its connectivity information.
These geometric attributes and topological relations
provide complementary information for identifying
mating entities in CAD assembly.

The topology-aware BRep encoder processes the face
and edge geometry through separate encoding branches.
The face branch extracts local surface features,
while the edge branch captures curve geometry and
boundary characteristics. The resulting entity
features are further refined by topology-guided
face--edge attention, allowing connected faces
and edges to exchange geometric information
according to their native incidence relationships.

For each part, the encoder produces a global
representation together with individual face
and edge tokens:
\begin{equation}
\begin{aligned}
\mathbf{Z}_k =
[&\mathbf{z}_{k}^{G};
\mathbf{z}_{k,1}^{F};
\ldots;
\mathbf{z}_{k,|\mathcal{F}_k|}^{F};\\
&\mathbf{z}_{k,1}^{E};
\ldots;
\mathbf{z}_{k,|\mathcal{E}_k|}^{E}].
\end{aligned}
\label{supp:input_tokens}
\end{equation}

The global token summarizes the overall geometry
and structural characteristics of the part,
while the face and edge tokens retain fine-grained
geometric and topological information required
for entity-level reasoning. By incorporating
topological context, the encoder can distinguish
geometrically similar entities based on their
surrounding structures, which is particularly
important when multiple candidate mating
features have similar local geometry.

Importantly, each entity token maintains an
explicit one-to-one correspondence with its
original CAD face or edge. The native entity
indices are preserved throughout geometric
sampling, feature encoding, and topology-guided
feature interaction. Sampled geometric points
are used only for feature extraction and do not
replace the original entity identifiers.
Consequently, the predicted mating entities
can be directly mapped back to the corresponding
faces or edges in the original BRep models,
ensuring consistency between neural predictions
and subsequent CAD execution.

\textbf{Projection into the LLM.}
The extracted BRep representations are mapped
into the hidden feature space of the LLM using
a lightweight MLP projector:
\begin{equation}
\mathbf{H}_k =
\mathcal{P}
\left(
\mathcal{E}_{\mathrm{BRep}}(\mathcal{G}_k)
\right),
\qquad k\in\{A,B\},
\label{supp:input_projection}
\end{equation}
where $\mathcal{E}_{\mathrm{BRep}}$ denotes the
topology-aware BRep encoder and $\mathcal{P}$
denotes the LLM-space projector.

Both parts are processed using the same BRep
encoder and projector with shared parameters,
ensuring that their geometric and topological
features are represented in a common embedding
space. The projected representations contain
a global token and entity-level tokens, together
with entity-type, native-index, and part-ID
information that distinguishes different CAD
entities and their associated parts.

The projected BRep tokens are subsequently
integrated with the assembly instruction and
provided to the LLM as continuous non-text
embeddings. The complete model input is
represented as
\begin{equation}
\mathbf{x} =
(\mathbf{H}_A,\mathbf{H}_B,\mathbf{q}),
\label{supp:assembly_input}
\end{equation}
where $\mathbf{q}$ denotes the textual assembly
instruction, and $\mathbf{H}_A$ and $\mathbf{H}_B$
represent the projected BRep tokens of Parts A
and B, respectively.

In practice, textual delimiters identify the
two input parts, while their corresponding BRep
embeddings provide the actual geometric and
topological information. The language model
jointly processes these continuous geometry
tokens and textual instructions to reason
about potential mating relationships.

Unlike approaches that rely on rendered views
or sampled point clouds, BRepAssemblyLLM directly
uses native CAD geometry as its input. No rendered
images, point clouds, or reference assembly
transformations are required. This design
preserves the correspondence between geometric
features and native CAD entities, enabling
the model to predict assembly actions that
can be directly interpreted by a CAD executor.

\subsection{Model Output Representation}

BRepAssemblyLLM predicts a structured assembly
action that jointly specifies the mating entities
and their relative placement. Rather than directly
generating an unconstrained rigid transformation,
the model first identifies the mating entities
and then predicts the remaining relative motion
in their local coordinate frames.

The complete assembly action is represented as
\begin{equation}
a=(p,\theta,d,f),
\qquad
p=(\tau,i,j),
\label{supp:output_action}
\end{equation}
where $p$ denotes the mating-entity tuple,
$\tau\in\{F,E\}$ specifies the entity type,
and $i$ and $j$ denote the native entity
indices in Parts A and B, respectively.
The remaining variables describe the relative
pose: $\theta$ is the axial rotation,
$d$ is the normalized axial offset, and
$f$ is the binary direction flip.

This structured representation separates
mating-entity selection from relative pose
estimation while connecting them through
the selected entity pair. The mating entities
establish the geometric references for the
assembly, and the pose parameters determine
the relative transformation between these
references.

\textbf{Mating-Entity Prediction.}
The LLM first predicts the mating-entity tuple
using constrained autoregressive decoding.
The candidate space consists of type-tagged
face--face and edge--edge pairs:
\begin{equation}
p=
\begin{cases}
(F,i,j), & \text{face--face mating},\\
(E,i,j), & \text{edge--edge mating}.
\end{cases}
\label{supp:entity_output}
\end{equation}

The type tag $\tau$ distinguishes faces from
edges, while $i$ and $j$ identify the selected
entities in Parts A and B. The predicted
indices refer to native BRep entities rather
than sampled geometric points.

To ensure valid entity selection, the decoder
restricts its predictions to the candidate
space defined by the input BRep models.
During autoregressive decoding, tokens that
would produce invalid entity types or
out-of-range indices are masked. Consequently,
the predicted entity tuple always belongs
to the valid type-tagged candidate space.

The entity-selection policy is conditioned on
the projected BRep tokens and the assembly
instruction. It evaluates candidate mating
relationships by leveraging both local entity
geometry and the surrounding topological
context captured by the BRep encoder.

For example, different cylindrical or circular
features may have similar geometric dimensions,
but their neighboring surfaces and connection
structures can differ significantly. By
incorporating topology-aware entity features,
the LLM can distinguish such candidates and
select the pair that best matches the intended
assembly relationship.

During supervised fine-tuning, the entity
decoder learns to predict ground-truth
mating-entity tuples. During reinforcement
learning, the entity-selection policy is
further optimized jointly with pose
prediction through CAD-guided rewards.

\textbf{Relative Pose Prediction.}
After selecting the mating-entity tuple $p$,
a lightweight probabilistic pose head predicts
the relative placement conditioned on the
selected entities and the LLM hidden
representations. Instead of directly
regressing a full six-degree-of-freedom
rigid transformation, we parameterize
the relative pose using three variables:
an axial rotation $\theta\in\mathbb{R}$,
a normalized axial offset $d\in\mathbb{R}$,
and a binary direction flip $f\in\{0,1\}$.

These three variables describe the remaining
relative motion after the selected mating
entities establish their local reference
frames. Specifically, $\theta$ controls
rotation about the local mating axis,
$d$ specifies translation along that axis,
and $f$ determines whether the mating
axis direction is flipped. This compact
parameterization allows the model to
predict a complete rigid transformation
using the geometric constraints provided
by the selected entities.

To support stochastic action sampling during
reinforcement learning, the pose head predicts
probability distributions over the three
pose variables rather than directly outputting
deterministic values. Specifically, it produces
five distribution parameters:
\begin{equation}
\mathbf{o}_{\mathrm{pose}} =
[\mu_\theta,\sigma_\theta,\mu_d,\sigma_d,q_f],
\label{supp:pose_output_format}
\end{equation}
where $\mu_\theta$ and $\sigma_\theta$ represent
the mean and standard deviation of the axial
rotation distribution, and $\mu_d$ and
$\sigma_d$ represent those of the normalized
axial offset distribution. The parameter
$q_f\in[0,1]$ denotes the probability
of selecting the flipped orientation
$f=1$.

Thus, although the final relative pose
is described by three variables
$(\theta,d,f)$, the probabilistic pose head
outputs five parameters to characterize
their corresponding distributions.
The first two pairs define Gaussian
distributions for the continuous rotation
and translation variables, while the
remaining parameter defines a Bernoulli
distribution for the binary flip state.

Conditioned on the model input $\mathbf{x}$
and the selected mating pair $p$, the
pose policy is factorized as
\begin{equation}
\begin{aligned}
&\pi_\psi(\theta,d,f\mid\mathbf{x},p)\\
&=
\mathcal{N}(\theta;\mu_\theta,\sigma_\theta^2)
\mathcal{N}(d;\mu_d,\sigma_d^2)
\operatorname{Bern}(f;q_f).
\end{aligned}
\label{supp:pose_policy}
\end{equation}

The complete assembly policy combines
the discrete mating-entity distribution
with the conditional pose distribution:
\begin{equation}
\begin{aligned}
\pi_\psi(a\mid\mathbf{x})
={}&\pi_\psi(p\mid\mathbf{x})\\
&\cdot\pi_\psi(\theta,d,f\mid\mathbf{x},p).
\end{aligned}
\label{supp:joint_action_policy}
\end{equation}
This factorization explicitly couples
entity selection and pose estimation:
the LLM first selects a mating pair,
and the pose head predicts the remaining
motion conditioned on that selection.

During Stage III, the model samples
complete assembly actions from this
joint policy for CAD-guided GRPO.
For each input pair, multiple candidate
actions are generated by sampling both
the mating-entity tuple and the
corresponding pose variables.
The sampled pose parameters satisfy
\begin{equation}
\begin{aligned}
\theta &\sim
\mathcal{N}(\mu_\theta,\sigma_\theta^2),\\
d &\sim
\mathcal{N}(\mu_d,\sigma_d^2),\\
f &\sim
\operatorname{Bern}(q_f).
\end{aligned}
\label{supp:pose_sampling}
\end{equation}

The sampled axial rotation is directly
applied without clipping, since the
rotation matrix is periodic in $\theta$.
The normalized axial offset is converted
into native CAD length units using the
scale factor $s=\max(D_A,D_B)$, where
$D_A$ and $D_B$ denote the bounding-box
diagonal lengths of Parts A and B.
The binary flip state determines whether
an additional $180^\circ$ rotation about
the local $x$-axis is applied.

Each sampled pose, together with its
selected mating entities, defines a
complete assembly action that can be
executed and evaluated by the CAD kernel.
The resulting geometric rewards are used
to optimize the joint action policy
through GRPO. Both the entity-selection
log-probability and the pose-parameter
log-probabilities contribute to the
policy optimization objective.

During inference, stochastic sampling
is replaced by deterministic prediction.
Specifically, we use the means of the
two Gaussian distributions and select
the more probable binary flip state:
\begin{equation}
\hat{\theta}=\mu_\theta,\qquad
\hat{d}=\mu_d,\qquad
\hat{f}=\mathbb{I}(q_f\geq 0.5),
\label{supp:pose_inference}
\end{equation}
where $\mathbb{I}(\cdot)$ denotes the
indicator function.

The resulting three pose parameters
are then combined with the local
mating frames extracted from the
selected native BRep entities to
construct the final rigid transformation.
This procedure enables direct pose
prediction without requiring iterative
geometric search during inference.

\textbf{Executable Assembly Output.}
After obtaining the mating-entity tuple
and relative pose parameters, the CAD
executor converts the predicted action
into an executable rigid transformation.

First, the executor resolves the native
entity indices $i$ and $j$ to identify
the corresponding faces or edges in
the original CAD models. For each selected
analytic entity with a well-defined
mating axis, the CAD kernel extracts
an axis point and a unit axis direction.

A local right-handed coordinate frame
is then constructed for each entity.
Its $z$-axis is aligned with the mating
axis, while the $x$-axis is determined
by projecting a deterministic adjacent-edge
tangent onto the plane perpendicular to
the axis. The $y$-axis is defined by
the cross product of the $z$-axis
and $x$-axis. When a stable adjacent
tangent is unavailable, a deterministic
fallback based on the least-aligned
world-coordinate axis is used.

The resulting local mating frames are
represented as
\begin{equation}
\mathbf{T}_{A\leftarrow i} =
\begin{bmatrix}
\mathbf{R}_A & \mathbf{p}_A\\
\mathbf{0}^{\top} & 1
\end{bmatrix},
\qquad
\mathbf{T}_{B\leftarrow j} =
\begin{bmatrix}
\mathbf{R}_B & \mathbf{p}_B\\
\mathbf{0}^{\top} & 1
\end{bmatrix},
\label{supp:local_frames}
\end{equation}
where $\mathbf{R}_A$ and $\mathbf{R}_B$
denote the orientations of the local
mating frames, and $\mathbf{p}_A$
and $\mathbf{p}_B$ denote their origins
in the corresponding part coordinate
systems.

Given these local frames, the three
predicted pose parameters determine
the relative transformation from
Part B to Part A:
\begin{equation}
\begin{aligned}
\mathbf{T}_{B\rightarrow A}
={}&\mathbf{T}_{A\leftarrow i}
\begin{bmatrix}
\mathbf{R}_z(\theta)\mathbf{F}(f)
& sd\mathbf{e}_z\\
\mathbf{0}^{\top} & 1
\end{bmatrix}\\
&\cdot\mathbf{T}_{B\leftarrow j}^{-1},
\end{aligned}
\label{supp:output_transform}
\end{equation}
where $\mathbf{e}_z=[0,0,1]^\top$
denotes the local mating-axis direction,
$\mathbf{R}_z(\theta)$ represents
rotation about the local $z$-axis,
and $\mathbf{F}(f)$ determines
the direction flip:
\begin{equation}
\mathbf{F}(f)=
\begin{cases}
\mathbf{I}, & f=0,\\
\operatorname{diag}(1,-1,-1), & f=1.
\end{cases}
\label{supp:flip_matrix}
\end{equation}

When $f=0$, no additional orientation
change is applied. When $f=1$,
$\mathbf{F}(1)$ performs a $180^\circ$
rotation about the local $x$-axis,
reversing the mating-axis direction
while preserving a proper rigid rotation.
Thus, the flip operation is a rotation
rather than a reflection.

The scale factor $s=\max(D_A,D_B)$
is computed from the original CAD-space
bounding boxes of the two parts.
Multiplying the normalized offset $d$
by $s$ converts the predicted translation
into the native CAD length unit.
All local-frame origins and geometric
transformations remain in the original
CAD coordinate system, without
additional coordinate rescaling.

The final rigid transformation is
expressed as
\begin{equation}
\mathbf{T}_{B\rightarrow A}=
\begin{bmatrix}
\mathbf{R}&\mathbf{t}\\
\mathbf{0}^{\top}&1
\end{bmatrix}
\in\mathrm{SE}(3),
\label{supp:final_transform}
\end{equation}
where $\mathbf{R}\in\mathrm{SO}(3)$
and $\mathbf{t}\in\mathbb{R}^{3}$
denote the relative rotation and
translation, respectively.

Expanding the transformation gives
\begin{equation}
\begin{aligned}
\mathbf{R}
&=\mathbf{R}_A
\mathbf{R}_z(\theta)
\mathbf{F}(f)\mathbf{R}_B^\top,\\
\mathbf{t}
&=\mathbf{p}_A
+sd\mathbf{R}_A\mathbf{e}_z
-\mathbf{R}\mathbf{p}_B.
\end{aligned}
\label{supp:transform_expansion}
\end{equation}

Part A remains fixed, while the
executor transforms each point
$\mathbf{x}_B$ of Part B according to
\begin{equation}
\mathbf{x}_A=
\mathbf{R}\mathbf{x}_B+\mathbf{t}.
\label{supp:point_transform}
\end{equation}
The transformed Part B is then placed
in the coordinate frame of Part A
to obtain the final assembly.

To ensure valid CAD execution, the
executor checks the predicted entity
indices, local mating frames, and
rigid transformation. In particular,
the rotation matrix must satisfy
\begin{equation}
\begin{aligned}
\|\mathbf{R}^{\top}\mathbf{R}
-\mathbf{I}\|_F &< 10^{-4},\\
|\det(\mathbf{R})-1| &< 10^{-4}.
\end{aligned}
\label{supp:transform_validity}
\end{equation}

Invalid entity indices, unsupported
or degenerate mating axes, undefined
local frames, non-finite pose parameters,
and failed CAD transformations are
rejected. During reinforcement learning,
such actions receive the invalid-action
reward defined in the main paper.

Therefore, the predicted assembly
action preserves both the native
mating-entity references and the
corresponding executable rigid
transformation, establishing a direct
connection between BRep-based geometric
reasoning and CAD assembly execution.

\subsection{Detailed Assembly Prompt}
\label{supp:assembly_prompts}

We formulate CAD assembly as a unified task that
jointly considers mating-entity selection and
relative pose estimation. Given two native BRep
parts, the LLM reasons about their geometric
compatibility, topological relationships, and
spatial constraints to identify suitable mating
entities. The selected entities establish local
geometric references that constrain the relative
placement of the two parts. A lightweight
probabilistic pose head then estimates the
remaining relative motion conditioned on the
selected entities and LLM hidden representations,
enabling the prediction of executable assembly
transformations.

The same assembly instruction template is used
during supervised fine-tuning, reinforcement
learning, and inference. The instruction defines
the roles of the input parts, the criteria for
mating-entity selection, and the geometric
considerations relevant to relative pose
estimation. Although the complete assembly
action contains both entity and pose parameters,
the language decoder outputs only the mating-entity
tuple, while the pose head separately predicts
the axial rotation, normalized axial offset,
and direction flip. This design couples
entity-level reasoning with relative pose
estimation without requiring the LLM to
explicitly generate continuous pose parameters.

\textbf{Assembly Prompt.}

\begin{quote}
\small

\noindent\textbf{Role.}
You are an expert CAD assembly engineer
specializing in native BRep geometry,
topological reasoning, and rigid assembly.
Your task is to identify geometrically
compatible mating entities that establish
reliable references for estimating the
relative pose between two CAD parts.

\medskip

\noindent\textbf{Task.}
Given two unassembled CAD parts represented
by native BReps, determine the mating
entities that define their intended
assembly relationship and support
accurate relative pose estimation.

Part A is the fixed reference component,
while Part B is the moving component.
The objective is to determine an assembly
relationship that enables Part B to be
rigidly aligned and positioned relative
to Part A.

Analyze the geometric properties,
topological relationships, and spatial
compatibility of both parts to identify
the most appropriate pair of mating
faces or edges.

The selected entities must provide
well-defined local mating frames
for subsequent relative pose estimation.
Their geometric constraints will guide
the estimation of axial rotation,
axial translation, and direction
alignment, enabling executable
rigid assembly.

\medskip

\noindent\textbf{Input.}

\textbf{Part A:}
\texttt{\detokenize{<BREP_A>}}

\textbf{Part B:}
\texttt{\detokenize{<BREP_B>}}

Each part is represented by native
BRep geometry containing face and
edge attributes, geometric information,
and topological incidence relations.

The corresponding BRep features are
provided as continuous embeddings
while preserving their original
entity indices.

\medskip

\noindent\textbf{Instructions.}

Examine the geometric properties,
topological relationships, and
spatial constraints of candidate
mating entities in both parts.

Consider the following aspects
when identifying the mating pair:

\begin{itemize}

\item \textbf{Geometric compatibility:}
Compare the surface or curve types,
dimensions, and geometric characteristics
of candidate entities to determine
whether they support compatible
mating relationships.

\item \textbf{Axis compatibility:}
Examine the orientations and spatial
relationships of candidate mating
axes to determine whether they can
be consistently aligned through
rigid transformations.

\item \textbf{Topological context:}
Consider neighboring faces, bounding
edges, and local connectivity to
distinguish geometrically similar
entities and identify the intended
assembly connection.

\item \textbf{Pose compatibility:}
Evaluate whether candidate entities
provide stable local mating frames
that support feasible axial rotation,
translation along the mating axis,
and direction alignment.

\item \textbf{Assembly feasibility:}
Consider whether the candidate mating
pair can support a physically plausible
relative placement with appropriate
geometric contact and without
significant interpenetration.

\item \textbf{Entity validity:}
Ensure that the selected entities
correspond to valid native faces
or edges in the input CAD parts
and provide well-defined geometric
references for assembly execution.

\end{itemize}

Based on these geometric, topological,
and pose-related constraints, identify
one compatible mating pair that best
represents the intended assembly
relationship.

Select either a face--face pair
or an edge--edge pair using the
original native entity indices
of Parts A and B.

The selected entities will define
local mating frames for the subsequent
pose estimator, which determines
the relative rotation, axial offset,
and direction flip required to
position Part B relative to Part A.

\medskip

\noindent\textbf{Output.}

Return only the mating-entity
tuple in one of the following
formats:

\texttt{(F, face\_index\_A, face\_index\_B)}

or

\texttt{(E, edge\_index\_A, edge\_index\_B)}

Use \texttt{F} for face--face
mating and \texttt{E} for
edge--edge mating.

The first index must refer
to a native entity in Part A,
and the second index must
refer to a native entity
in Part B.

Do not include explanations,
additional text, or numerical
pose parameters. The relative
pose is estimated separately
by the pose head conditioned
on the selected mating entities.

\end{quote}

Here, \texttt{\detokenize{<BREP_A>}}
and \texttt{\detokenize{<BREP_B>}}
denote placeholders for the continuous
BRep embeddings of Parts A and B,
respectively. These placeholders
indicate the positions at which the
projected geometry tokens are
integrated into the LLM input,
rather than literal textual
descriptions of the CAD geometry.

The textual delimiters distinguish
the two parts, while the BRep
tokens provide their geometry-aware
and topology-aware representations.
Since each entity token retains
its original CAD index, the LLM
can directly identify mating
entities without requiring
additional entity-mapping steps.

Importantly, the assembly instruction
encourages the selection of mating
entities that are not only geometrically
compatible but also suitable for
subsequent pose estimation. The
selected entities provide local
geometric references, while the
pose head predicts the remaining
relative motion. This establishes
a direct connection between
mating-entity reasoning and
executable rigid assembly.

During Stage II, the assembly
instruction is paired with
ground-truth mating-entity
annotations for supervised
fine-tuning. The LLM learns
to predict valid type-tagged
entity tuples through constrained
autoregressive decoding. At this
stage, supervision is applied
to mating-entity selection only,
while the pose policy is initialized
in Stage III.

During Stage III, the same
assembly instruction is used
to generate complete assembly
actions for CAD-guided GRPO.
For each input pair, the
entity-selection policy first
samples a mating tuple, and
the probabilistic pose head
samples the corresponding
relative pose parameters
conditioned on the selected
entities and LLM representations.

The complete assembly action
is represented as
\begin{equation}
a=(p,\theta,d,f),
\qquad
p=(\tau,i,j),
\label{supp:prompt_action}
\end{equation}
where $p$ specifies the
selected mating entities,
$\theta$ denotes the axial
rotation, $d$ denotes
the normalized axial offset,
and $f$ represents the
binary direction flip.

Each sampled action is converted
into a rigid transformation
$\mathbf{T}_{B\rightarrow A}
\in\mathrm{SE}(3)$ using
the local mating frames
extracted from the selected
native BRep entities.

The CAD executor then applies
the transformation to Part B
while keeping Part A fixed.
For valid actions with correctly
selected mating entities,
the geometric reward encourages
surface contact and penalizes
interpenetration between
the transformed parts.
Invalid actions and incorrect
mating pairs receive separate
penalties, as defined in
the CAD-guided GRPO objective.

Through CAD-guided geometric
feedback, the joint policy
optimizes mating-entity selection
and relative pose estimation.
In particular, the pose head
learns to predict feasible
relative transformations that
improve geometric contact
while reducing interpenetration,
without requiring annotated
ground-truth transformations.

During inference, the same
assembly instruction is provided
with the two input BReps. The
constrained autoregressive
decoder first predicts a
valid mating-entity tuple.

Conditioned on the selected
pair and LLM hidden representations,
the pose head determines the
relative placement using the
predicted Gaussian means
$\mu_\theta$ and $\mu_d$,
together with the more
probable flip state.

The CAD executor then resolves
the predicted native entity
indices, constructs the
corresponding local mating
frames, and computes the
rigid transformation to
assemble Part B with Part A.

Unlike iterative geometric
search methods, the proposed
framework directly estimates
the relative pose through
a single forward inference
procedure. By coupling
topology-aware mating-entity
reasoning with geometry-constrained
pose estimation, the framework
establishes a consistent connection
between native BRep geometry,
language-based assembly reasoning,
and executable CAD assembly.

\section{Additional Details of Three-Stage Training}
\label{supp:training_details}

This section supplements Sec.~3.4 of the main paper with
details of data processing, parameter updates, stage
transitions, and reinforcement-learning implementation.
The three stages progressively establish a geometry--language
interface, learn mating-entity selection, and optimize
complete assembly actions using CAD feedback.
The training hyperparameters are summarized in
Table~\ref{tab:supp_training_config}, while the model,
sampling, and reward configurations are provided in
Table~\ref{tab:supp_model_config}.

\subsection{Stage I: Cross-Modal Alignment Pretraining}
\label{supp:training_stage1}

\paragraph{Contrastive alignment.}
We adopt the symmetric InfoNCE objective defined in the main paper to align BRep and text representations. Matched BRep--text pairs serve as positive samples, while other pairs within the batch serve as negatives. The geometry-to-text and text-to-geometry losses are equally weighted, with a batch size of 128.

\paragraph{Training and parameter transfer.}
The BRep encoder, LLM-space projector, and alignment head are jointly optimized, while the text encoder remains frozen. After pretraining, the BRep encoder and projector are retained for Stage II, while the auxiliary alignment head is discarded. The pretrained projector maps global, face, and edge tokens into the LLM hidden space, providing geometry-aware representations for subsequent assembly reasoning.

\subsection{Stage II: Supervised Mating-Entity Learning}
\label{supp:training_stage2}

\paragraph{Assembly inputs and supervision.}
Stage II uses the assembly training split described in the main paper. Each sample consists of two unassembled BRep parts, an assembly instruction, and an annotated mating-entity tuple $p^\star=(\tau^\star,i^\star,j^\star)$. The shared BRep encoder and projector extract geometry-aware tokens while preserving native entity indices. We adopt teacher forcing to train the LLM to predict the target entity sequence, with the supervised loss computed only on the output tokens.

\paragraph{Constrained decoding and optimization.}
The decoder enforces entity-type and index constraints to ensure valid mating-entity predictions. The BRep encoder and pretrained LLM base weights remain frozen, while the projector and LoRA adapters are optimized with an effective batch size of 32. The same decoding constraints are applied during training and inference.

\paragraph{Transfer to Stage III.}
Stage II focuses exclusively on mating-entity selection without pose supervision. The trained projector and LoRA adapters, together with the frozen BRep encoder, initialize the entity-selection policy in Stage III, where relative pose estimation is further optimized through CAD-guided reinforcement learning.

\subsection{Stage III: CAD-Guided GRPO}
\label{supp:training_stage3}

\paragraph{Pose-policy initialization.}
Stage III retains the entity-selection policy learned in Stage II and introduces a probabilistic pose head. Conditioned on the selected mating entities and LLM representations, the pose head predicts five parameters:
\begin{equation}
\mathbf{o}_{\mathrm{pose}}
=
[\mu_\theta,\ell_\theta,\mu_d,\ell_d,\ell_f],
\label{eq:supp_pose_raw_outputs}
\end{equation}
where $\mu_\theta$ and $\mu_d$ denote the means of axial rotation and normalized offset, $\ell_\theta$ and $\ell_d$ parameterize their log-standard deviations, and $\ell_f$ is the direction-flip logit. The standard deviations are obtained by exponentiating log-values clipped to $[-5,2]$, while the flip probability is $q_f=\operatorname{sigmoid}(\ell_f)$. The final linear layer is initialized with zero weights and bias $[0,\log(\pi/2),0,\log(0.03),0]^\top$.

\paragraph{Action sampling.}
For each input pair, the policy samples $G=8$ complete assembly actions. Each action consists of a constrained mating-entity tuple $p$ and pose parameters $(\theta,d,f)$ sampled from the corresponding Gaussian and Bernoulli distributions. Different actions may select different mating entities, enabling joint exploration of entity selection and relative pose estimation. Entity decoding uses a temperature of 1.0 and top-$p$ of 1.0. The effective batch size is 32, yielding 256 candidate actions per optimization update.

\paragraph{CAD evaluation and rewards.}
Each sampled action is converted into a rigid transformation and evaluated by the CAD executor. Invalid actions and incorrect mating pairs receive separate penalties, while valid actions with correct mating entities are evaluated using geometric contact and penetration rewards. Contact is computed using 1,024 surface samples per part, and penetration is measured from solid intersections. Ground-truth poses and Chamfer distance are not used for reward computation, allowing pose estimation to be optimized through geometric feedback without explicit pose supervision.

\paragraph{Joint policy optimization.}
The GRPO objective jointly optimizes entity selection and pose estimation using the likelihood of the complete assembly action:
\begin{equation}
\begin{aligned}
\log\pi_\psi(a\mid\mathbf{x})
={}&
\log\pi_\psi(p\mid\mathbf{x})\\
&+\log\mathcal{N}(\theta;\mu_\theta,\sigma_\theta^2)\\
&+\log\mathcal{N}(d;\mu_d,\sigma_d^2)\\
&+\log\operatorname{Bern}(f;q_f).
\end{aligned}
\label{eq:supp_joint_action_logprob}
\end{equation}
Advantages are normalized within each group of eight actions, with a numerical stabilizer of $10^{-5}$. The reference policy is initialized at the beginning of Stage III and remains frozen. We adopt the clipped GRPO objective and KL regularization described in the main paper. Only the projector, LoRA adapters, and pose head are updated, while the BRep encoder and LLM base weights remain frozen.

\subsection{Optimization and Numerical Implementation}
\label{supp:training_optimization}

Each training stage uses an independent AdamW optimizer and learning-rate schedule, with optimizer states reinitialized at stage transitions. We adopt a 5\% linear warm-up followed by cosine decay to 10\% of the peak learning rate. Gradient clipping is applied before optimizer updates. Training uses BF16 mixed precision, while contrastive similarities, action log-probabilities, and loss computations use FP32. CAD evaluation is performed in the original coordinate system using the native precision of the CAD kernel.

\clearpage
\begin{table*}[t]
\centering
\caption{\textbf{Training hyperparameters of BRepAssemblyLLM across three stages.}}
\label{tab:supp_training_config}
\small
\setlength{\tabcolsep}{6pt}
\renewcommand{\arraystretch}{1.12}
\begin{tabularx}{\textwidth}{@{}Xccc@{}}
\toprule
\textbf{Hyperparameter}
& \textbf{Stage I}
& \textbf{Stage II}
& \textbf{Stage III} \\
\midrule
Training Objective
& Symmetric InfoNCE
& SFT
& GRPO \\

Training Epochs
& 200
& 100
& 20 \\

Number of GPUs
& 4
& 4
& 4 \\

Optimizer
& AdamW
& AdamW
& AdamW \\

BRep Encoder LR
& $1\times10^{-4}$
& Frozen
& Frozen \\

Projector LR
& $1\times10^{-4}$
& $1\times10^{-4}$
& $1\times10^{-5}$ \\

Alignment Head LR
& $1\times10^{-4}$
& --
& -- \\

LoRA LR
& --
& $2\times10^{-5}$
& $5\times10^{-6}$ \\

Pose Head LR
& --
& --
& $1\times10^{-5}$ \\

Effective Batch Size per Optimizer Step
& 128
& 32
& 32 prompts \\

Per-GPU Microbatch Size
& 32
& 2
& 1 prompt \\

Gradient Accumulation Steps
& 1
& 4
& 8 \\

InfoNCE Contrastive Batch Size
& 128
& --
& -- \\

Cross-GPU Feature Gathering
& Enabled
& --
& -- \\

Weight Decay
& 0.01
& 0.01
& 0.01 \\

Adam $(\beta_1,\beta_2)$
& $(0.9,0.999)$
& $(0.9,0.999)$
& $(0.9,0.999)$ \\

Adam $\epsilon$
& $10^{-8}$
& $10^{-8}$
& $10^{-8}$ \\

LR Scheduler
& Cosine
& Cosine
& Cosine \\

Warm-up Ratio
& 5\%
& 5\%
& 5\% \\

Minimum-to-Peak LR Ratio
& 0.1
& 0.1
& 0.1 \\

Global Gradient $\ell_2$-Norm Clip
& 1.0
& 1.0
& 1.0 \\

Mixed Precision
& BF16
& BF16
& BF16 \\

InfoNCE Temperature $\tau$
& 0.07
& --
& -- \\

LoRA Rank
& --
& 16
& 16 \\

LoRA Alpha
& --
& 32
& 32 \\

LoRA Dropout
& --
& 0.05
& 0.05 \\

GRPO Group Size $G$
& --
& --
& 8 \\

GRPO Policy-Ratio Clip Range $\varepsilon$
& --
& --
& 0.2 \\

KL Coefficient $\beta_{\mathrm{KL}}$
& --
& --
& 0.01 \\

Random Seed
& 42
& 42
& 42 \\
\bottomrule
\end{tabularx}
\end{table*}

\begin{table*}[t]
\centering
\caption{\textbf{Model, geometry encoding, pose prediction, and geometric reward hyperparameters of BRepAssemblyLLM.}}
\label{tab:supp_model_config}
\small
\setlength{\tabcolsep}{6pt}
\renewcommand{\arraystretch}{1.10}
\begin{tabularx}{\textwidth}{@{}lXl@{}}
\toprule
\textbf{Component}
& \textbf{Hyperparameter}
& \textbf{Value} \\
\midrule
LLM
& Backbone
& Qwen2.5-VL-3B \\

LLM
& Hidden Dimension
& 2048 \\

BRep Encoder
& Feature Dimension
& 256 \\

Face Encoder
& PTv3 Blocks
& 2 \\

Edge Encoder
& Transformer Blocks
& 2 \\

BRep Encoder
& Topology Attention Layers / Heads per Layer
& 4 / 8 \\

BRep Encoder
& Topology Attention FFN Dimension
& 1024 \\

BRep Encoder
& Topology Attention Dropout
& 0.1 \\

Geometry Sampling
& Samples per Face (Reference / Min / Max)
& 256 / 64 / 512 \\

Geometry Sampling
& Samples per Edge
& 64 \\

Geometry Sampling
& Curvature-Adaptive Fraction of Edge Samples
& 0.5 \\

Projector
& MLP Dimensions
& $256 \rightarrow 1024 \rightarrow 2048$ \\

Alignment Head
& MLP Dimensions
& $2048 \rightarrow 1024 \rightarrow 512$ \\

Text Encoder
& Backbone
& CLIP ViT-B/32 text encoder \\

Text Encoder
& Output Embedding Dimension
& 512 \\

Pose Head
& MLP Dimensions
& $2048 \rightarrow 512 \rightarrow 5$ \\

Pose Head
& Dropout
& 0.0 \\

LLM Input
& Maximum Total Sequence Length
& 4096 tokens \\

Entity Prediction
& Maximum Generated Output Length
& 32 tokens \\

Pose Initialization
& Initial $(\mu_\theta,\sigma_\theta)$
& $(0,\pi/2)$ \\

Pose Initialization
& Initial $(\mu_d,\sigma_d)$
& $(0,0.03)$ \\

Pose Initialization
& Initial Flip Probability $q_f$
& 0.5 \\

Pose Prediction
& Log-std Range for $\theta$ and $d$
& $[-5,2]$ \\

GRPO
& Advantage Stabilizer $\epsilon_A$
& $10^{-5}$ \\

GRPO
& Entity Rollout Temperature
& 1.0 \\

GRPO
& Entity Rollout Top-$p$
& 1.0 \\

GRPO
& Entity Rollout Top-$k$ Filtering
& Disabled \\

GRPO
& Optimization Epochs per Rollout Batch
& 1 \\

CAD Evaluation
& Contact-Reward Surface Samples per Part
& 1024 \\

CAD Evaluation
& CD Evaluation Surface Samples per Part
& 4096 \\

CAD Evaluation
& Contact Scale $\sigma_c$
& $0.01s$ \\

CAD Evaluation
& CAD Distance-Query Tolerance
& $10^{-5}s$ \\

CAD Evaluation
& Rotation Orthogonality Tolerance
& $10^{-4}$ \\

CAD Evaluation
& Rotation Determinant Tolerance
& $10^{-4}$ \\

Assembly Reward
& Contact Weight $\lambda_c$
& 5 \\

Assembly Reward
& Overlap Weight $\lambda_o$
& 50 \\

Assembly Reward
& Reward Modulation $\beta_r$
& 0.5 \\

Assembly Reward
& Invalid-Action Reward
& $-2$ \\

Assembly Reward
& Valid Incorrect-Pair Reward
& $-1$ \\
\bottomrule
\end{tabularx}
\end{table*}

\end{document}